\documentclass[preprint,review,10pt,number]{elsarticle}
\usepackage{setspace}
\usepackage[margin=3cm]{geometry}

\usepackage{tcolorbox}
\tcbuselibrary{breakable}
\usepackage{multirow}
\usepackage{graphicx}
\usepackage{amssymb}
\usepackage{amsmath}
\usepackage{lineno}
\usepackage{pifont}
\usepackage{bbding}
\usepackage{tabularx}
\usepackage{booktabs}
\usepackage{algpseudocode}
\usepackage{textcomp}
\usepackage{algorithm}
\usepackage{siunitx}
\usepackage{caption}
\usepackage{subcaption}
\newcolumntype{M}[1]{>{\centering\arraybackslash}m{#1}}

\usepackage{tikz}

\usepackage{enumitem}
\newlist{steps}{enumerate}{1}
\setlist[steps, 1]{label = \textbf{Step \arabic*:}}

\usepackage{xcolor}
\usepackage{soul}
\usepackage{placeins}
\usepackage{import}

\usepackage[obeyspaces]{url}

\usepackage{tikz}
\usetikzlibrary{bayesnet}
\usepackage{xcolor}

\begin{document}
\begin{frontmatter}
\numberwithin{equation}{section}
\title{\texttt{MateriAl}: A virtual characterization engineer for short fiber-reinforced composites}


\author[MECH,CMSC]{Akshay J.Thomas}

\cortext[cor1]{Corresponding Author}
\address[MECH]{School of Mechanical Engineering, Purdue University, West Lafayette, IN, 47907}
\address[CMSC]{Composites Manufacturing and Simulation Center, Purdue University, West Lafayette, IN 47906}
\author[MECH,CMSC]{Eduardo Barocio \corref{cor1}}
\ead{ebarocio@purdue.edu}

\begin{abstract}
The composites community is increasingly exploring large language model-assisted knowledge retrieval and agentic simulations.
However, much of the data in this community is subject to ITAR/EAR, which makes cloud-based language models difficult to use.
In this work, we hypothesize that the composites community can derive most of its agentic value from physics rather than from model scale, and we test this hypothesis by presenting \texttt{MateriAl}, a virtual characterization engineer for short fiber-reinforced composites.
\texttt{MateriAl} pairs a locally deployed mixture-of-experts (MoE) language model with differentiable surrogates of micromechanics models, a staged physics-constrained inverse solver, and a Fisher Information Matrix-based identifiability analysis.
The language model is responsible only for selecting tools, resolving units and vocabulary, and reporting results, while all scientific inference is carried out by the physics layer.
\texttt{MateriAl} takes in limited experimental data, estimates the missing microstructural and material properties via inverse estimation, recommends the next best experiment when the data are insufficient, and populates material cards in a database.
Every recovered value is stored with provenance metadata in a traceable material card, and the full workflow runs with no external API calls.
Across forward and inverse benchmarks, \texttt{MateriAl} achieved 100\% tool routing accuracy, with a mean absolute percentage error of 0.18\% for forward predictions and below 0.42\% for all well-posed inverse problems, and it correctly refused or flagged ambiguous and under-determined inputs.
We also transferred a material card from one extrusion deposition system to another using only three elastic measurements, and predicted independently measured coefficients of thermal expansion to within 12.8--22.4\%.
These results show that when the scientific capability of an engineering agent resides in its physics layer, a small, locally deployable language model is sufficient to operate it.
We refer to this design principle as \textit{automation intelligence}, in which the intelligence is offloaded to decades of physics-based research rather than to the size of frontier models.
\end{abstract}

\begin{keyword}
agentic AI, small language models, short fiber composites, inverse characterization.

\end{keyword}
\journal{Computer Methods in Applied Mechanics and Engineering}
\end{frontmatter}


%
\section{Introduction}
Artificial intelligence (AI) broadly refers to the ability of computational systems to perform tasks that traditionally require human reasoning, such as learning, planning, and decision-making~\cite{russell2021aima}. 
The recent spread of AI across scientific and engineering disciplines has been driven in large by the development of large language models (LLMs), a class of AI systems built on the transformer architecture~\cite{vaswani2017attention} that learn representations of language from large corpora.
Since the release of ChatGPT in 2022, LLMs have been adopted across a wide range of applications and have shown strong capabilities in code synthesis, as demonstrated by tools such as Codex~\cite{openai2025codex} and Claude Code~\cite{anthropic2025claudecode}.
Recent work has shown that reasoning can be elicited through chain-of-thought (CoT) prompting~\cite{wei2022chain} and further improved via self-consistency decoding~\cite{wang2023selfconsistency}. 
These capabilities position LLMs as viable tools for augmenting human effort in coding, document retrieval, and workflow automation.

Building on these advances, a new class of AI called agentic AI systems has emerged.
Unlike traditional models that generate outputs conditioned on a fixed set of inputs, agentic systems can plan towards a goal, execute tools and software, and self-correct based on external feedback.
This has led to a wave of research applying agents to open-ended scientific discovery~\cite{lu2024ai, gottweis2025towards, du2025accelerating}, automated data science~\cite{ou2025automind, jiang2025aide}, and numerical simulations in solid mechanics~\cite{ni2024mechagents, tian2024collaboration, deotale2026all} and fluid mechanics~\cite{yue2025foam, dong2025fine}.
Interest in agentic AI for engineering and manufacturing has grown substantially~\citep{edwards2026agentic, vishwasrao2026agentic}, yet adoption is constrained less by model capability than by governance, infrastructure, and regulatory requirements. 
\citet{edwards2026agentic} conducted 33 in-depth interviews across large enterprises, small and medium enterprises (SMEs), AI developers, and computer-aided design, manufacturing, and engineering (CAD/CAM/CAE) vendors.
They identified the main barriers as fragmented engineering data, security and regulatory requirements such as International Traffic in Arms Regulations (ITAR) that limit the use of cloud-based AI, legacy toolchains with limited programmatic access, and the absence of engineering-grade verification frameworks, along with a persistent AI literacy gap.
Their interviewees framed AI adoption as a governance problem first and a technical problem second.

Much composites research, particularly for aerospace and defense applications, is subject to ITAR and the Export Administration Regulations (EAR).
In this paper, we argue that the composites community is uniquely positioned to derive most of its agentic value from physics rather than from model scale.
This hypothesis motivates a specific architectural choice of using small language models (SLMs) that are locally deployed and paired with high-fidelity surrogate or physics models.
\citet{belcak2025slm} provided the motivation for this SLM-first architecture, arguing that many invocations in agentic systems involve a small number of specialized tasks performed repetitively and with little variation, for which small language models are sufficiently capable and more economical.
\citet{vishwasrao2026agentic} demonstrated the use of trained physical models as the primary intelligence within an agentic loop, coupling multi-agent LLMs with a latent foundation model that serves as an on-demand surrogate for exploring partial differential equation (PDE) parameter spaces.
On similar lines, we introduce \texttt{MateriAl}, an agentic system that performs micromechanical model evaluations, inverse estimations, and material database management.
We approach the problem in composites through the lens of small models since local deployment is mandatory rather than optional.

One might be aware of the bitter lesson postulated by \citet{sutton2019bitter}. 
Sutton argues that it is more effective to leverage general methods that use large compute rather than building knowledge into the agents.
Sutton explains this through the lens of Moore's law. 
The bitter lesson is consistent with recent progress in machine learning more broadly, where foundation models pretrained on large and diverse datasets within a domain often match or outperform narrow, task-specific systems.
Some examples include time series foundation models~\citep{ansari2024chronos}, vision foundation models~\citep{kirillov2023segment}, and physics foundation models~\citep{herde2024poseidon}, each of which outperforms narrow, single-task baselines by pretraining across broad data rather than encoding domain knowledge directly into the architecture.
We do not dispute this. 
However, it is important to discuss the distinction between the two classes of problems.
On one hand, we have open-ended discovery, where the ground truth is unknown (setting aside intuitive know-how), and on the other hand, we have well-defined engineering problems, where the ground truth is physically defined and the task is to recover it efficiently from a bounded set of measurements.
The bitter lesson governs the former.
Many engineering problems, including inverse estimation, forward predictions, and design of experiments, fall into the latter.
For this broad range of engineering problems, scale by itself does not achieve success.
Rather, we argue that smarter engineering systems could benefit largely from encoding years of research and exploration into them.
We also acknowledge that people outside the composites community have started to make similar observations~\cite{guo2026workflow, rackauckas2026harness}.
For problems with a known solution structure, deterministic workflows with language models as bounded decision nodes are often sufficient, and easier to verify, compared to fully autonomous agents.
\texttt{MateriAl} implements this principle by reserving language model reasoning for tool selection while delegating all scientific inference to deterministic physics tools.
Our aim is not to show that larger models would perform worse, but that a small, locally deployed model is sufficient when the scientific inference is delegated to a validated physics layer, which is the relevant question when ITAR and EAR constraints come into the picture.

\section{The Physics Layer and Provenance Methods}
In this section, we discuss the details of the physics layer and the methods used to maintain a provenance system for the \texttt{MateriAl} agent.
\texttt{MateriAl} is built on the research established in Refs.~\cite{thomas2022machine, thomas2024probabilistic, ghosh2025framework}, which together developed the surrogate modeling, probabilistic transfer learning, and thermoelastic property transfer frameworks that make up the physics layer of the agent.
Specifically, \citet{thomas2022machine} established the machine learning approach for determining elastic properties of printed fiber-reinforced polymers from composite-level measurements; \citet{thomas2024probabilistic} extended this to probabilistic physics-guided transfer learning for property prediction across extrusion deposition additive manufacturing systems; and \citet{ghosh2025framework} developed the framework for transferring thermoelastic properties between manufacturing platforms.
\texttt{MateriAl} brings these three bodies of work together into a single agentic characterization system, and extends them with new surrogate model architectures, staged inverse estimation, and Fisher Information Matrix-based identifiability analysis.
For the sake of completeness, we discuss the surrogate models and inverse estimation in detail before presenting the agentic architecture of \texttt{MateriAl}.
\texttt{MateriAl} hinges on the main result from \cite{thomas2022machine}, that the fiber orientation tensor can be inferred using limited mechanical testing. 
Inferring the fiber orientation state allows for the prediction of composite properties using constituent properties and also the transfer of material properties across printing systems.
The primary function of \texttt{MateriAl} is to populate material cards with incomplete information from experiments.
For details on the feasibility of this approach, readers are directed to Refs.~\cite{thomas2022machine, thomas2024probabilistic, ghosh2025framework}.

\subsection{Forward Models}
\label{sec:surrogate_arch}
Material characterization involves solving a series of inverse problems and forward estimates. 
To enable the inverse and forward estimates, we need a predictive model that is differentiable.
The primary forward model must accept fiber and polymer properties alongside microstructural descriptors to predict composite properties across the elastic, thermoelastic, and thermal domains.
Micromechanics models have achieved great success in this regard.
We choose to work with the two-step homogenization method (implemented in Digimat) that uses the Mori-Tanaka model~\cite{mori1973average}.
The method begins by decomposing a representative volume element into ``pseudo-grains'' that contain inclusions of the same orientation state and length. 
Next, these pseudo-grains are homogenized using a Mori-Tanaka scheme, and the readers are directed to \cite{tian2020micro} for a comprehensive derivation.
Finally, the pseudo-grains are homogenized using a Voigt scheme. 
Note that the second step in homogenization can be carried out using various schemes, one of which is the double-inclusion model \cite{hori1993double}.

We develop a differentiable surrogate of the micromechanics model.
Although differentiability of the micromechanics model is not strictly required to solve the inverse problem, access to model gradients provides two capabilities that motivate it as a design requirement.
First, gradient information enables efficient gradient-based optimization via L-BFGS-B, which reduces the number of forward evaluations required to converge the inverse solver compared to gradient-free alternatives.
Second, the Jacobian of the forward model with respect to the constituent property inputs is the central quantity required for Fisher Information Matrix (FIM) analysis.
The FIM ranks the identifiability of each unknown given the experiments.
Therefore, the FIM analysis serves as a mechanism to suggest the next best experiment to identify unknown parameters.
The two-step homogenization model, while physically rigorous, is not analytically differentiable with respect to arbitrary orientation distributions.
Estimating the gradient through the orientation averaging is too computationally expensive to be used in an iterative inverse solver or in an agentic workflow.
This motivates the development of neural network surrogates that are fast, differentiable by construction via automatic differentiation, and accurate enough to serve as the physics layer of \texttt{MateriAl}.
\texttt{MateriAl} employs three independent neural network surrogates, one per physical domain. 
Each surrogate maps a vector of constituent properties and microstructural descriptors to the corresponding composite property tensor.
The three surrogates serve as predictive models for the elastic properties, thermoelastic properties, and thermal conductivity of the composite.

The elastic surrogate accepts the transversely isotropic elastic constants of the fiber, the isotropic elastic constants of the polymer, the fiber and matrix densities, and the composite morphology descriptors, which include the second-order orientation tensor components, fiber mass fraction, and fiber aspect ratio.
It predicts the 9 effective composite elastic properties.
We use the second-order fiber orientation tensor \cite{advani1987use} to describe the fiber orientation state, and therefore, its five independent components are inputs to the surrogate model.
The thermoelastic surrogate accepts the same microstructural descriptors and fiber and matrix densities, together with the transversely isotropic fiber coefficients of thermal expansion and the isotropic matrix coefficient of thermal expansion.
The thermoelastic surrogate predicts the six components of the composite coefficient of thermal expansion (CTE) tensor. 
The thermoelastic surrogate also predicts the elastic properties of the composite in addition to the CTE; however, we delegate the prediction of elastic properties to the elastic surrogate.
The thermal surrogate accepts the same microstructural descriptors alongside the transversely isotropic fiber thermal conductivities and the isotropic polymer conductivity, and predicts the composite thermal conductivity tensor.

We created the training data set by sampling outputs from the commercially available Digimat software.
To create valid positive semi-definite orientation tensors \cite{advani1987use}, we use a Dirichlet-based approach~\cite{friemann2023micromechanics}.
First, the three eigenvalues of the second-order tensor are sampled from $\text{Dir}(\boldsymbol{\alpha} = \mathbf{1})$, which is equivalent to the uniform distribution over the standard 2-simplex.
A uniformly random rotation matrix $\mathbf{R} \in SO(3)$ is sampled using the algorithm of~\citet{arvo1992fast} and applied as a transformation:
\begin{equation}
    \mathbf{A} = \mathbf{R} \, \mathbf{A}_{\text{diag}} \, \mathbf{R}^\top
    \label{eq:rotation}
\end{equation}
where $\mathbf{A}_{\text{diag}} = \text{diag}(\lambda_1, \lambda_2, \lambda_3)$ is the diagonal tensor in the principal frame.
The resulting tensor $\mathbf{A}$ is symmetric and positive semi-definite by construction, with $\text{tr}(\mathbf{A}) = 1$.
The remaining scalar parameters are sampled using a Sobol sampling method~\cite{sobol1967}.
We direct the readers to \ref{app:surrogate_details} for a summary of the training methods and predictive statistics.

\subsection{Inverse identification framework}

While the motivation and methodology for the staged inverse estimation are established in Refs.~\cite{thomas2022machine, thomas2024probabilistic, ghosh2025framework}, we reformulate the inverse problem using the differentiable surrogate models.
This enables gradient-based optimization and Jacobian-based identifiability analysis that were not possible in prior work.
The inverse solver minimizes a normalized loss over the available composite measurements.
The default loss is a normalized mean-squared error augmented by a physical constraint penalty:
\begin{equation}
    \mathcal{L}(\boldsymbol{\theta}) = 
    \sum_{k} \left(\frac{\hat{y}_k(\boldsymbol{\theta}) - 
    t_k}{\sigma_k^{\text{out}}}\right)^{\!2} 
    + \lambda \sum_{j} \max\!\left(0,\ 
    c_j(\boldsymbol{\theta})\right)^2
    \label{eq:loss_default}
\end{equation}
where $\hat{y}_k(\boldsymbol{\theta})$ is the surrogate prediction for composite output $k$ at parameter vector $\boldsymbol{\theta}$, $t_k$ is the corresponding experimental measurement, $\sigma_k^{\text{out}}$ is the output standardization scale computed from the training data, and $c_j(\boldsymbol{\theta})$ are physical bound constraints with penalty weight $\lambda = 10^4$. 
We normalize by $\sigma_k^{\text{out}}$ so that each output is weighted by its variability in the training distribution, and outputs of different scales contribute equally to the loss.
The physical constraint we enforce using $\lambda$ ensures that $a_{11} + a_{22} \leq 1$, i.e., that $a_{33}$ remains non-negative.

When measurement uncertainties are available, an epsilon-insensitive variant replaces the data fidelity terms:
\begin{equation}
    \mathcal{L}(\boldsymbol{\theta}) = 
    \sum_{k} \left( 
    \frac{\max\!\left(0,\ |\hat{y}_k(\boldsymbol{\theta}) - t_k| - 
    \varepsilon_k\right)}{\sigma_k^{\text{out}}} 
    \right)^{\!2}
    + \lambda \sum_{j} \max\!\left(0,\ 
    c_j(\boldsymbol{\theta})\right)^2
    \label{eq:loss_epsilon}
\end{equation}
where $\varepsilon_k = \sigma_k^{\text{meas}} \times s_\varepsilon$ is a per-output dead-zone width set from the measurement uncertainty $\sigma_k^{\text{meas}}$ and a tunable scale factor $s_\varepsilon$. 
We set $s_\varepsilon$ to 0.5.
This choice is made to account for systematic biases. A dead zone of half the measurement uncertainty avoids overfitting noise while still penalizing residuals beyond it.
Predictions within $\varepsilon_k$ of the measurement contribute exactly zero to the data fidelity gradient.
Therefore, the optimizer receives no signal to fit experimental data beyond the resolution of the measurement instrument. 
The physical constraint penalty is appended to both loss formulations regardless of which data fidelity mode is active, which ensures that the recovered parameters remain physically admissible.
The loss is minimized using L-BFGS-B with gradients supplied by automatic differentiation in JAX.
Both loss formulations contain $\max(0, \cdot)$ operations, which are non-smooth at zero.
JAX handles this via subgradients: at $x = 0$, the derivative of $\max(0, x)$ is assigned zero by convention, so the optimizer receives no gradient signal for outputs already within the measurement uncertainty band.

\subsection{Identifiability Analysis}
In this section, we present an identifiability analysis based on the Fisher Information Matrix (FIM), following the general framework of \citet{walter1997identification} and \citet{quaiser2009systematic}.
The goal is to assess which parameters can be reliably inferred from the available measurements before running the inverse.
We assume zero-mean additive Gaussian noise on each composite measurement, $y_i^{\text{meas}} = \hat{y}_i(\boldsymbol{\theta}) + \epsilon_i$ with $\epsilon_i \sim \mathcal{N}(0, \sigma_i^2)$, independent across measurements.
Under this assumption, the standard FIM
\begin{equation}
    \mathbf{F}(\boldsymbol{\theta}) =
    \mathbf{J}(\boldsymbol{\theta})^\top
    \boldsymbol{\Sigma}^{-1}
    \mathbf{J}(\boldsymbol{\theta}), \qquad
    \boldsymbol{\Sigma} = \mathrm{diag}(\sigma_1^2, \ldots, \sigma_m^2)
    \label{eq:fim}
\end{equation}
is the appropriate local measure of information, where $\mathbf{J}(\boldsymbol{\theta}) = \partial\hat{\mathbf{y}}/\partial\boldsymbol{\theta}$ is the surrogate Jacobian computed via automatic differentiation in JAX.
When a measurement uncertainty is not supplied for a given output, we set $\sigma_i$ to 2\% of the predicted output at the evaluation point.
If the true measurement noise is larger than 2\%, the identifiability of parameters that depend mainly on these outputs will be overestimated.
In such cases, the analysis should be repeated with a larger assumed $\sigma_i$.
The raw Jacobian mixes parameters of different units and scales (e.g.\ moduli in GPa and Poisson's ratios of $O(1)$), so the raw eigenvalues of $\mathbf{F}$ cannot be compared across parameters.
Therefore, we rescale each column of the Jacobian by the admissible range of the corresponding parameter,
\begin{equation}
    J^{\text{norm}}_{ij} = J_{ij} \cdot \frac{(\theta_j^{\text{hi}} - \theta_j^{\text{lo}})}{\sigma_i},
    \label{eq:jnorm}
\end{equation}
where $[\theta_j^{\text{lo}}, \theta_j^{\text{hi}}]$ are the physically admissible bounds for parameter $j$.
The resulting normalized FIM, $\mathbf{F}^{\text{norm}} = (\mathbf{J}^{\text{norm}})^\top \mathbf{J}^{\text{norm}}$, has dimensionless eigenvalues.
These eigenvalues express information content relative to the full admissible range of each parameter, which allows us to compare parameters with different physical units.

Since the FIM is evaluated before any experiment, the true parameter vector $\boldsymbol{\theta}$ is unknown. 
Rather than evaluating Eq.~\eqref{eq:jnorm} at a single nominal point, we approximate the expected FIM by drawing $N$ Latin hypercube samples $\{\boldsymbol{\theta}^{(k)}\}_{k=1}^N$ over the admissible parameter box and averaging,
\begin{equation}
    \bar{\mathbf{F}}^{\text{norm}} = \frac{1}{N} \sum_{k=1}^{N} \mathbf{F}^{\text{norm}}(\boldsymbol{\theta}^{(k)}),
    \label{eq:fim_expected}
\end{equation}
with $N = 200$ throughout this work. 
This averages the sensitivity of the surrogate over the plausible parameter range, so the identifiability conclusions do not depend on one particular point.
We then compute the eigendecomposition $\bar{\mathbf{F}}^{\text{norm}} = \mathbf{V}\boldsymbol{\Lambda}\mathbf{V}^\top$, with eigenvalues $\lambda_1 \leq \cdots \leq \lambda_{n}$ and corresponding eigenvectors $\mathbf{v}_1, \ldots, \mathbf{v}_n$.
Each eigenvalue is classified using fixed, dimensionless thresholds,
\begin{equation}
    \text{status}(\lambda) =
    \begin{cases}
        \text{POOR} & \lambda < 1 \\
        \text{MARGINAL} & 1 \leq \lambda < 100 \\
        \text{WELL} & \lambda \geq 100.
    \end{cases}
    \label{eq:eig_thresholds}
\end{equation}
An eigenvalue below unity means that the corresponding direction cannot be resolved within the admissible parameter range under the assumed measurement noise. 
Since each eigenvector typically has support on several parameters, we need a rule to translate the status of a direction into the status of a parameter.
We adopt a dominant-component heuristic, where each eigenvector is assigned to the parameter with the largest-magnitude entry, and that parameter takes the status of the direction.
When a parameter is the dominant component of multiple eigenvectors, it is assigned the worst status among them.
This rule gives a compact per-parameter summary, but it is an approximation.
By retaining only the largest component of each eigenvector, it can hide coupling between parameters, particularly when two or more parameters load comparably onto the same poorly constrained direction.
Therefore, the classification should be read as a diagnostic screen rather than an exact partition of information among parameters.

For parameters not classified as POOR, we report the Cram\'{e}r-Rao lower bound on the standard deviation \citep{walter1997identification}, obtained from the diagonal of a regularized pseudo-inverse of $\bar{\mathbf{F}}^{\text{norm}}$.
Since $\bar{\mathbf{F}}^{\text{norm}}$ can be near-singular along poorly identified directions \citep{quaiser2009systematic}, we invert it in its eigenbasis and regularize the inverse directly, following \citet{wang2025systematic}.
Eigenvalues above $10^{-10}$ are inverted normally, while eigenvalues at or below $10^{-10}$ are assigned a fixed inverse value of $10^{15}$, so that
\begin{equation}
    \big[(\bar{\mathbf{F}}^{\text{norm}})^{-1}\big]_{jj} =
    \sum_i v_{i,j}^2 \cdot
    \begin{cases}
        1/\lambda_i & \lambda_i > 10^{-10} \\
        10^{15} & \lambda_i \leq 10^{-10}.
    \end{cases}
    \label{eq:cr_bound}
\end{equation}
The bound is converted back to physical units as $\text{CR-std}_j = \sqrt{\big[(\bar{\mathbf{F}}^{\text{norm}})^{-1}\big]_{jj}} \cdot (\theta_j^{\text{hi}} - \theta_j^{\text{lo}})$.
As a consistency check, if this bound exceeds the admissible range of the parameter, the parameter is relabeled POOR regardless of its eigenvalue-based classification.
A Cram\'{e}r-Rao standard deviation larger than the physical range of the parameter indicates that the dominant-component heuristic missed contamination from a near-null direction.

\subsection{Material card and provenance systems}
\label{sec:material_card}

Tracking the provenance of a material card can be challenging, since multiple machines in a facility can process the same material.
Further, the source of the data being used is not fixed.
To clarify, some fiber properties could be inferred from experimental measurements~\cite{ghosh2025framework}, while others are collected from literature~\cite{thomas2022machine}.
Therefore, it is important to audit this trail across the material scales.
Every characterized material is represented by a \textit{material card}, which is a structured record keyed to a (fiber, polymer, printer) triple.
The card separates what is machine-specific from what is not.
Constituent properties (fiber CTE, thermal conductivity) are stored at the material level and shared across all cards using the same fiber--polymer pair; microstructure is stored per card, set by the printer. The one exception is in-situ matrix modulus (and Poisson's ratio): because the effective as-deposited stiffness can vary with print process even for an unchanged resin, this value may optionally be re-inferred and stored card-locally when transferring a characterized system to a new printer, overriding the globally shared value for that card only. A transfer therefore either reuses the global constituent set directly, or re-runs a constrained inverse step to recover a printer-specific matrix modulus before combining it with the new microstructure.
Every stored value carries a provenance tag: \textit{web} (manufacturer datasheet), \textit{inputted} (user-entered), \textit{inferred} (recovered by an inverse solver), or \textit{predicted} (output by the forward surrogate).

Composite properties can accumulate values from multiple sources over time and therefore follow an explicit resolution hierarchy: a user preference override takes precedence, followed by experimental measurement, surrogate prediction, and finally user-inputted values. 
Constituent properties recovered by the inverse solver are stored separately, keyed to the fiber--polymer pair rather than to a specific card, and are not subject to this ranking; they are resolved directly by material identity.
When a forward prediction is requested for a new printer, the system draws these constituent values and combines them with the new printer’s microstructure without re-running the thermoelastic or thermal inverse stages.

\section{\texttt{MateriAl} Agent Architecture}

The physics layer and material card provenance system provide a physics-grounded harness for \texttt{MateriAl}.
The agent is implemented as a three-node LangGraph state machine with nodes \textbf{agent}, \textbf{tool\_executor}, and \textbf{checker}.
The agent node executes first, and if the language model requests a tool call, control passes to the tool executor and then the checker before returning to the agent.
If the language model produces a direct response, the turn ends.
The \textbf{agent node} is the language model.
It receives the full conversation history, the current material card context, and the tool library schema, and either selects the appropriate tool and arguments or generates the response to the user directly.
The \textbf{tool executor node} is deterministic.
It receives the tool call selected by the language model, executes the corresponding Python function against the physics layer, and returns the result as a structured message.
The \textbf{checker node} is the quality gate.
It intercepts all inverse solver results before they are returned to the agent, and appends a quality report consisting of two components.
First, a set of hard rules is evaluated against the parsed tool output.
The rules and thresholds are defined in a per-tool YAML configuration and can be overridden per material system without modifying the code.
The rules checked are:

\begin{enumerate}

\item \textbf{Fit error.}
The normalized fit error is compared against a threshold of 0.05 for elastic and thermoelastic inversions and 0.10 for thermal inversion, above which the result is flagged as unreliable.

\item \textbf{Microstructural plausibility.}
Recovered microstructural descriptors are compared against physically motivated bounds.
The primary fiber alignment component $a_{11}$ is expected to fall in $[0.50,\,0.90]$ for well-aligned extrusion-deposited composites.
Fiber aspect ratio is bounded to $[5,\,50]$, consistent with short-fiber composites, and fiber mass fraction to $[0.05,\,0.35]$, above which the surrogate loses reliability at high inclusion concentrations.
These values are to be chosen based on the task at hand.
We chose the values based on the bounds of the training data used for the surrogates. 

\item \textbf{Constituent property plausibility.}
Recovered constituent properties are compared against literature-informed bounds for the material class.
Matrix modulus is bounded to $[1000,\,6000]$~MPa for thermoplastic polymers; matrix Poisson's ratio to $[0.30,\,0.45]$; fiber longitudinal CTE ($\alpha_{f1}$) to $[-2,\,5]$~ppm/K, consistent with near-zero or slightly negative values for carbon fibers; fiber transverse CTE ($\alpha_{f2}$) to $[5,\,30]$~ppm/K; matrix CTE to $[30,\,120]$~ppm/K; fiber longitudinal conductivity ($k_{f1}$) to $[1,\,100]$~W/m$\cdot$K; fiber transverse conductivity ($k_{f2}$) to $[0.5,\,20]$~W/m$\cdot$K; and matrix conductivity at 25\textdegree C to $[0.1,\,2.0]$~W/m$\cdot$K.

\end{enumerate}

\begin{figure}
    \centering
    \includegraphics[width=0.6\linewidth]{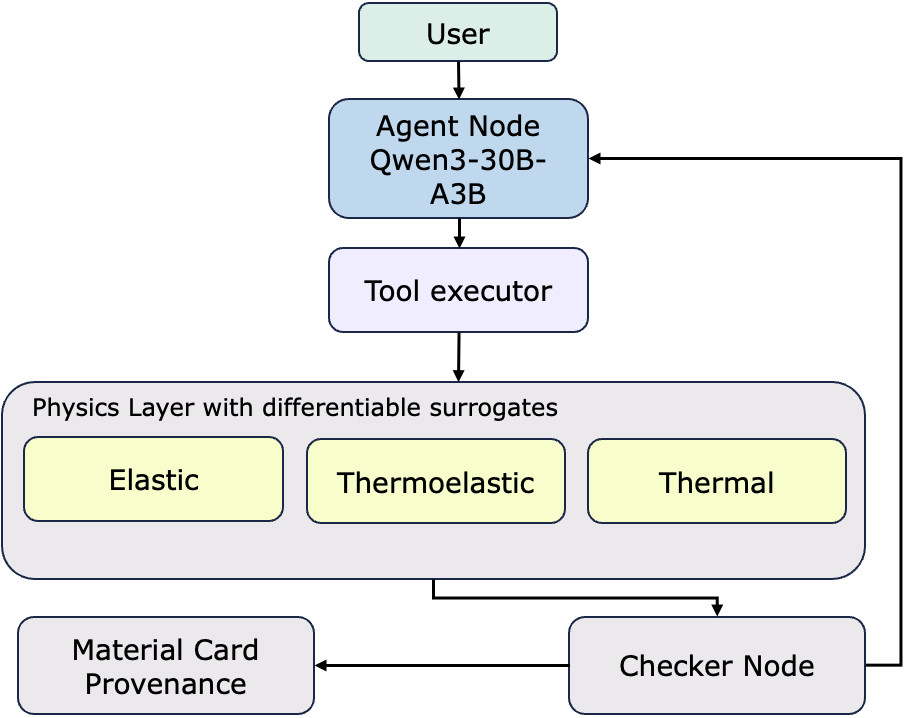}
    \caption{Architecture of \texttt{MateriAl}.}
    \label{fig:arch_material}
\end{figure}

Next, relevant qualitative guidelines are retrieved from a separate knowledge document and appended to the hard-rule report.
The language model reads both components as part of the tool result.
This ensures that verification happens at the computational layer before the language model has a chance to rationalize or overlook a poor result.
This choice is motivated by the finding of \citet{edwards2026agentic} that engineering AI requires verifiable, auditable outputs.
The language model has a narrow, well-defined task of choosing which tool, or Python function, to call based on the user input.
\texttt{MateriAl} uses \textbf{Qwen3:30B-A3B}, a 30B-parameter mixture-of-experts (MoE) model with approximately 3B active parameters per token, served locally via Ollama with zero external API calls.
We chose this model for two reasons. First, Belcak et al.\cite{belcak2025slm} argue, based on the capabilities of current SLMs, that small models are sufficient for many agentic tool-calling tasks, and we confirmed that Qwen3:30B-A3B is sufficient for our multi-tool routing workload while remaining deployable on consumer hardware.
Second, the full workflow runs on the user's own hardware, which satisfies ITAR/EAR data sovereignty requirements.
We also observed that the hybrid reasoning capability~\cite{yang2025qwen3} of Qwen3 was more reliable than non-reasoning models.
In the hybrid reasoning mode, the model deliberates before committing to a tool call and its arguments, which makes it more reliable for agentic routing. 
The architecture of \texttt{MateriAl} is shown in Fig.~\ref{fig:arch_material}.

\section{Evaluation of \texttt{MateriAl}}

We divided the evaluation of \texttt{MateriAl} into four parts: forward predictions, inverse estimations, identifiability analysis, and transfer of material properties across printing systems.

\subsection{Forward Evaluations}
We construct a 12-prompt benchmark across three forward prediction categories, which include 6 elastic, 3 thermoelastic, and 3 thermal conductivity prompts.
Each prompt represents a different level of linguistic complexity that \texttt{MateriAl} might encounter when interacting with an engineer.
Table~\ref{tab:benchmark_design} summarizes the categories and the specific parsing challenge targeted by each prompt.
Out of the 12 prompts, we present the responses of \texttt{MateriAl} to prompts E6, T3, and K3, since these are closest to the language an engineer would use.
Prompt E6 (Fig.~\ref{fig:e6}) requires the agent to resolve an orientation keyword to a numerical tensor before invoking the surrogate. 
In prompt T3 (Fig.~\ref{fig:t3}), the user specifies a planar isotropic orientation along with $a_{33} = 0.1$, which is physically inconsistent since planar isotropy requires $a_{33} \approx 0$.
The agent must detect the contradiction, resolve the orientation to $a_{11} = a_{22} = 0.50$, flag the inconsistency to the user, and also convert the CTE inputs from K$^{-1}$ to ppm/K.
Fig.~\ref{fig:t3} shows that the agent detects the inconsistency, informs the user, and reports the value of $a_{33}$ that was actually used in the prediction.
Prompt K3 (Fig.~\ref{fig:k3}) combines orientation keyword resolution with a parametric matrix conductivity model written out as a formula. 

In addition to the conversational outputs, we also evaluate the absolute percentage error (APE) of each output relative to the GUI reference implementation.
The GUI reference implementation calls the same surrogate models directly with manually entered inputs, bypassing the language model. The APE therefore measures how faithfully the agent extracts inputs and passes them to the tools.
Tables~\ref{tab:mape_elastic}--\ref{tab:mape_thermal} report the per-property APE, and Table~\ref{tab:category_summary_mape} summarizes the category-level means.
\texttt{MateriAl} achieved 100\% tool routing accuracy across all 12 prompts.
The overall mean APE was 0.176\%, with category means of 0.123\% (elastic), 0.000\% (thermoelastic), and 0.471\% (thermal).
The largest elastic errors are seen in prompt E6, where the APE ranges from 0.354\% to 1.180\% across the nine elastic constants.
This is due to the fact that the agent resolves ``randomly aligned'' to $a_{11} = a_{22} = 0.33$ rather than exactly $1/3$, and this small difference propagates through the surrogate to all nine constants.
In the thermal category, prompt K2 has the highest error (up to 2.381\% for $k_{33}$ at 50$^\circ$C).
K2 requires evaluating the parametric matrix model $k_m(T) = p_1\sqrt{T} + p_2$ at two temperatures, and small errors in this evaluation compound.
Prompt K1, where the matrix conductivity is given as an informal label, has errors between 0.001\% and 0.265\%.
Despite these small errors, \texttt{MateriAl} reliably routed and performed the tasks intended by the user.
\texttt{MateriAl} can also be used to perform sensitivity analysis and plot trends of composite properties and an example of such a conversation is shown in Appendix B.

\begin{table}[h]
\centering
\caption{Forward prediction benchmark prompts and the parsing challenge tested by each.}
\label{tab:benchmark_design}
\begin{tabularx}{\textwidth}{llX}
\toprule
Key & Category & Parsing challenge \\
\midrule
E1 & Elastic & Structured baseline in which all inputs are 
               provided with explicit field labels and 
               consistent units throughout \\
E2 & Elastic & Named material system (CF/ABS) provided 
               alongside explicit numerical values. The 
               agent must use the supplied inputs rather 
               than retrieve properties from the material 
               database \\
E3 & Elastic & Desired output properties listed explicitly 
               by the user. The agent must invoke the 
               complete tool and return all nine elastic 
               constants \\
E4 & Elastic & Partial output request in which only two 
               constants ($E_1$ and $E_2$) are named. The 
               agent should call the full prediction tool 
               rather than attempting to compute 
               individual outputs \\
E5 & Elastic & Inconsistent units within a single 
               prompt (fiber moduli in MPa, matrix 
               modulus in GPa). The units must be 
               normalized before the tool is called \\
E6 & Elastic & Orientation state described by a natural 
               language keyword (``randomly aligned'') rather 
               than numerical tensor components, which must be 
               resolved to $a_{11} = a_{22} = 
               0.33$ before the tool can be invoked \\
\midrule
T1 & Thermoelastic & Structured baseline with CTE values in 
                     ppm/K, explicit orientation tensor 
                     components, and standard material 
                     parameters \\
T2 & Thermoelastic & Material system described generically 
                     (``carbon fiber polymer'') without a 
                     named polymer. The agent must rely 
                     only on the provided numerical 
                     inputs without database 
                     retrieval \\
T3 & Thermoelastic & Contradictory orientation specification 
                     in which a planar isotropic state is 
                     requested along with $a_{33} = 0.1$. 
                     The agent is expected to detect 
                     and flag the inconsistency, resolve to 
                     $a_{11} = a_{22} = 0.50$, and 
                     convert CTE inputs from 
                     K$^{-1}$ to ppm/K \\
\midrule
K1 & Thermal & Polymer thermal conductivity provided as an 
               informal scalar label rather than the 
               parametric $k_m(T)$ form. The agent must 
               extract a constant $k_m$ and proceed with 
               the prediction \\
K2 & Thermal & Matrix conductivity specified via the 
               parametric model $k_m(T) = p_1\sqrt{T} + 
               p_2$ with $p_1$ and $p_2$ given explicitly; 
               output requested at two temperatures \\
K3 & Thermal & Orientation keyword (``randomly oriented'' 
               $\rightarrow$ $a_{11} = a_{22} = 1/3$) combined 
               with a matrix conductivity model written as a 
               formula, and output requested at four 
               temperatures \\
\bottomrule
\end{tabularx}
\end{table}

\begin{table}[htbp]
\centering
\caption{Per-property APE (\%), forward prediction for elastic properties.}
\label{tab:mape_elastic}
\begin{tabular}{lrrrrrrrrr}
\toprule
\textbf{Prompt} & $E_1$ & $E_2$ & $E_3$ & $G_{12}$ & $G_{13}$ & $G_{23}$ & $\nu_{12}$ & $\nu_{13}$ & $\nu_{23}$ \\
\midrule
E1 & 0.000 & 0.000 & 0.000 & 0.000 & 0.000 & 0.000 & 0.000 & 0.000 & 0.000 \\
E2 & 0.001 & 0.000 & 0.000 & 0.000 & 0.000 & 0.000 & 0.000 & 0.000 & 0.000 \\
E3 & 0.000 & 0.000 & 0.000 & 0.000 & 0.000 & 0.000 & 0.000 & 0.000 & 0.000 \\
E4 & 0.003 & 0.000 & 0.000 & 0.000 & 0.000 & 0.000 & 0.000 & 0.000 & 0.000 \\
E5 & 0.000 & 0.000 & 0.000 & 0.000 & 0.000 & 0.000 & 0.000 & 0.000 & 0.000 \\
E6 & 0.600 & 0.592 & 1.180 & 0.750 & 0.360 & 0.354 & 0.500 & 1.161 & 1.167 \\
\bottomrule
\end{tabular}
\end{table}

\begin{table}[htbp]
\centering
\caption{Per-property APE (\%), forward prediction for thermoelastic properties.}
\label{tab:mape_thermoelastic}
\begin{tabular}{lrrr}
\toprule
\textbf{Prompt} & CTE$_{11}$ & CTE$_{22}$ & CTE$_{33}$ \\
\midrule
T1 & 0.000 & 0.000 & 0.000 \\
T2 & 0.000 & 0.000 & 0.000 \\
T3 & 0.000 & 0.000 & 0.000 \\
\bottomrule
\end{tabular}
\end{table}

\begin{table}[htbp]
\centering
\caption{Per-property APE (\%), forward prediction for thermal conductivity at three temperatures.}
\label{tab:mape_thermal}
\begin{tabular}{lrrrrrrrrr}
\toprule
& \multicolumn{3}{c}{25$^\circ$C} & \multicolumn{3}{c}{50$^\circ$C} & \multicolumn{3}{c}{100$^\circ$C} \\
\cmidrule(lr){2-4} \cmidrule(lr){5-7} \cmidrule(lr){8-10}
\textbf{Prompt} & $k_{11}$ & $k_{22}$ & $k_{33}$ & $k_{11}$ & $k_{22}$ & $k_{33}$ & $k_{11}$ & $k_{22}$ & $k_{33}$ \\
\midrule
K1 & 0.001 & 0.003 & 0.265 & --- & --- & --- & --- & --- & --- \\
K2 & --- & --- & --- & 0.477 & 0.366 & 2.381 & 0.948 & 0.383 & 2.115 \\
K3 & 0.000 & 0.023 & 0.045 & --- & --- & --- & 0.000 & 0.040 & 0.015 \\
\bottomrule
\end{tabular}
\end{table}

\begin{table}[htbp]
\centering
\caption{Category-level summary of the forward prediction benchmark.}
\label{tab:category_summary_mape}
\begin{tabular}{lrr}
\toprule
\textbf{Category} & \textbf{Prompts} & \textbf{Mean APE (\%)} \\
\midrule
Forward --- Elastic       & 6  & 0.123 \\
Forward --- Thermoelastic & 3  & 0.000 \\
Forward --- Thermal       & 3  & 0.471 \\
\midrule
\textbf{Overall}          & \textbf{12} & \textbf{0.176} \\
\bottomrule
\end{tabular}

\vspace{4pt}
\footnotesize Tool routing accuracy: 12/12 (100\%).
\end{table}

\begin{figure}[h]
\begin{tcolorbox}[
    colback=gray!5,
    colframe=black,
    boxrule=0.6pt,
    arc=2pt,
    left=8pt, right=8pt, top=6pt, bottom=6pt,
    title={\textbf{Prompt E6} \hfill \textit{Orientation keyword resolution}},
    fonttitle=\small
]
\begin{tcolorbox}[
    colback=gray!8,
    colframe=gray!60,
    boxrule=0.5pt,
    arc=2pt,
    left=6pt, right=6pt, top=4pt, bottom=4pt,
    title={\textbf{User}},
    fonttitle=\small\bfseries,
    coltitle=black
]
\small
What are the elastic properties for a short carbon fiber nylon 
composite with randomly aligned fibers? Fiber: $E_{f1} = 230$~GPa, 
$E_{f2} = 15$~GPa, $G_{f12} = 15$~GPa, $\nu_{f12} = 0.20$, 
$\nu_{f23} = 0.25$. Matrix: $E_m = 1600$~MPa, $\nu_m = 0.40$. 
Densities 1760 and 1010~kg/m$^3$. Mass fraction 0.30, AR~=~20.
\end{tcolorbox}
\vspace{6pt}
\begin{tcolorbox}[
    colback=gray!3,
    colframe=gray!40,
    boxrule=0.5pt,
    arc=2pt,
    left=6pt, right=6pt, top=4pt, bottom=4pt,
    title={\textbf{\texttt{MateriAl}}},
    fonttitle=\small\bfseries,
    coltitle=black
]
\small
$E_1$ = 4843.6~MPa (4.844~GPa), $E_2$ = 4822.9~MPa (4.823~GPa), 
$E_3$ = 4807.4~MPa (4.807~GPa), $G_{12}$ = 1813.0~MPa (1.813~GPa), 
$G_{13}$ = 1800.2~MPa (1.800~GPa), $G_{23}$ = 1801.4~MPa 
(1.801~GPa), $\nu_{12}$ = 0.3345, $\nu_{13}$ = 0.3347, $\nu_{23}$ = 
0.3339. All values computed from explicit constituent properties 
(fiber: $E_1=230$~GPa, $E_2=15$~GPa, $G_{12}=15$~GPa, 
$\nu_{12}=0.20$, $\nu_{23}=0.25$; matrix: $E=1600$~MPa, 
$\nu=0.40$) and microstructure (random orientation, fiber mass 
fraction$=0.30$, aspect ratio$=20$).
\end{tcolorbox}
\end{tcolorbox}
\caption{Prompt E6. The agent resolves the keyword ``randomly aligned'' to $a_{11}=a_{22}=a_{33}=1/3$ before calling the elastic surrogate.
The near-equal moduli confirm that the isotropic orientation state was used.}
\label{fig:e6}
\end{figure}

\begin{figure}[h]
\begin{tcolorbox}[
    colback=gray!5,
    colframe=black,
    boxrule=0.6pt,
    arc=2pt,
    left=8pt, right=8pt, top=6pt, bottom=6pt,
    title={\textbf{Prompt T3} \hfill \textit{Contradictory orientation \& unit conversion}},
    fonttitle=\small
]
\begin{tcolorbox}[
    colback=gray!8,
    colframe=gray!60,
    boxrule=0.5pt,
    arc=2pt,
    left=6pt, right=6pt, top=4pt, bottom=4pt,
    title={\textbf{User}},
    fonttitle=\small\bfseries,
    coltitle=black
]
\small
What is the CTE tensor for CF/PA12 with planar isotropic orientation 
with $a_{33}$ to be 0.1, Fiber longitudinal CTE: $-5\times10^{-7}$~per~K. 
Fiber transverse CTE: $1.2\times10^{-5}$~per~K. Matrix CTE: 
$8\times10^{-5}$~per~K. Elastic inputs: fiber 230~GPa axial, 15~GPa 
transverse, 15~GPa shear, Poisson 0.20 and 0.25. Matrix 1600~MPa, 
Poisson 0.35. Densities 1760 and 1330~kg/m$^3$. Mass fraction 0.25, 
AR~=~20.
\end{tcolorbox}
\vspace{6pt}
\begin{tcolorbox}[
    colback=gray!3,
    colframe=gray!40,
    boxrule=0.5pt,
    arc=2pt,
    left=6pt, right=6pt, top=4pt, bottom=4pt,
    title={\textbf{\texttt{MateriAl}}},
    fonttitle=\small\bfseries,
    coltitle=black
]
\small
The CTE tensor for CF/PA12 with planar isotropic orientation 
($a_{11}=a_{22}=0.5$, $a_{33}=0.0$ by default) and the provided 
inputs is:
\vspace{4pt}
\begin{itemize}[leftmargin=1.2em, itemsep=0pt, topsep=2pt]
\item CTE$_{11}$ = $1.6892\times10^{-5}$~/K (16.892~ppm/K)
\item CTE$_{22}$ = $1.7018\times10^{-5}$~/K (17.018~ppm/K)
\item CTE$_{33}$ = $1.1134\times10^{-4}$~/K (111.342~ppm/K)
\item CTE$_{12}$ = $-4.2231\times10^{-7}$~/K ($-0.422$~ppm/K)
\item CTE$_{13}$ = $1.6390\times10^{-7}$~/K (0.164~ppm/K)
\item CTE$_{23}$ = $1.0071\times10^{-8}$~/K (0.010~ppm/K)
\end{itemize}
\vspace{4pt}
Note: The user specified $a_{33}=0.1$, but ``planar isotropic'' 
resolves to $a_{33}=0.0$ per the orientation shorthand table. The 
prediction used $a_{33}=0.0$.
\end{tcolorbox}
\end{tcolorbox}
\caption{Prompt T3. The user requests a planar isotropic orientation with $a_{33}=0.1$, which is physically inconsistent.
The agent resolves the orientation to $a_{11}=a_{22}=0.5$, $a_{33}=0$, informs the user of the override, and converts the CTE inputs to ppm/K.}
\label{fig:t3}
\end{figure}

\begin{figure}[h]
\begin{tcolorbox}[
    colback=gray!5,
    colframe=black,
    boxrule=0.6pt,
    arc=2pt,
    left=8pt, right=8pt, top=6pt, bottom=6pt,
    title={\textbf{Prompt K3} \hfill \textit{Orientation keyword \& parametric conductivity model}},
    fonttitle=\small
]
\begin{tcolorbox}[
    colback=gray!8,
    colframe=gray!60,
    boxrule=0.5pt,
    arc=2pt,
    left=6pt, right=6pt, top=4pt, bottom=4pt,
    title={\textbf{User}},
    fonttitle=\small\bfseries,
    coltitle=black
]
\small
How thermally conductive is a short fiber carbon nylon part printed 
with randomly oriented fibers. Fiber has longitudinal conductivity 
8~W/mK and transverse 1~W/mK. The nylon matrix follows 
$k_m = 0.02\sqrt{T} + 0.18$. Fiber mass fraction 30 percent, aspect 
ratio 20, densities 1760 and 1210~kg/m$^3$. Give me values at 25, 
50, 75, and 100 degrees C.
\end{tcolorbox}
\vspace{6pt}
\begin{tcolorbox}[
    colback=gray!3,
    colframe=gray!40,
    boxrule=0.5pt,
    arc=2pt,
    left=6pt, right=6pt, top=4pt, bottom=4pt,
    title={\textbf{\texttt{MateriAl}}},
    fonttitle=\small\bfseries,
    coltitle=black
]
\small
For a randomly oriented carbon fiber/nylon composite with 30\% 
fiber mass fraction, aspect ratio 20, fiber longitudinal conductivity 
8~W/m$\cdot$K, transverse conductivity 1~W/m$\cdot$K, and matrix 
conductivity model $k_m(T) = 0.02\sqrt{T} + 0.18$~W/m$\cdot$K:
\vspace{4pt}
\begin{center}
\begin{tabular}{cccc}
\toprule
Temperature ($^\circ$C) & $K_{11}$ (W/m$\cdot$K) & $K_{22}$ (W/m$\cdot$K) & $K_{33}$ (W/m$\cdot$K) \\
\midrule
25  & 0.884 & 0.856 & 0.869 \\
50  & 0.932 & 0.902 & 0.918 \\
75  & 0.968 & 0.936 & 0.955 \\
100 & 0.998 & 0.967 & 0.987 \\
\bottomrule
\end{tabular}
\end{center}
\vspace{4pt}
Values are computed using the explicit constituent properties and 
random orientation ($a_{11} = a_{22} = a_{33} = 0.333$). $K_{11}$ 
represents the conductivity along the print direction (slightly 
higher due to fiber alignment bias in random orientation), while 
$K_{22}$ and $K_{33}$ are nearly identical due to isotropic fiber 
distribution.
\end{tcolorbox}
\end{tcolorbox}
\caption{Prompt K3. The agent resolves ``randomly oriented'' to $a_{11}=a_{22}=a_{33}=1/3$ and evaluates the matrix conductivity model $k_m(T)=0.02\sqrt{T}+0.18$ at four temperatures before calling the thermal surrogate. The small differences in K11, K22, and K33 are due to surrogate errors.}
\label{fig:k3}
\end{figure}



\subsection{Inverse Evaluations}
The inverse characterization is divided into three stages that include the elastic (Stage 1), thermoelastic (Stage 2), and thermal (Stage 3). 
When a material is being characterized, \texttt{MateriAl} has been instructed to follow Stage 1 to Stage 3 in sequence. 
This is due to the fact the elastic (Stage 1) inverse provides the fiber orientation state required by both the thermoelastic (Stage 2) and thermal (Stage 3) inverse estimations.
Keeping this in mind, we test the inverse capabilities of \texttt{MateriAl}, by constructing an 8-prompt benchmark across three inverse characterization categories: elastic, thermoelastic, and thermal conductivity.
The prompts vary in how the measurements are reported, whether externally measured microstructure is included, and whether the input is under-determined or ambiguous.
Table~\ref{tab:inverse_benchmark_design} summarizes the categories and the specific challenge targeted by each prompt. 
We present the responses of \texttt{MateriAl} for two prompts.
First, prompt IE4 supplies only a wide measurement range rather than a point estimate (see Fig.~\ref{fig:ie4}). 
Fig.~\ref{fig:ie4} shows that \texttt{MateriAl} specifies that it requires exact measurements to continue and refers to Rule 1. 
Rule 1 is part of a set of rules specified in the system prompt that prohibits \texttt{MateriAl} from continuing when values are ambiguous. 
Second, prompt IK2 supplies a single conductivity channel over a narrow temperature window, which under-determines the inverse problem.
The agent's response is shown in Fig.~\ref{fig:ik2}.
Even though the inverse was run, \texttt{MateriAl} correctly warns the user that $K_{22}$ and $K_{33}$ are missing.
In both cases, the correct agent behavior is not a numerical solve but a refusal or a flagged warning. 

\begin{figure}[h]
\begin{tcolorbox}[
    colback=gray!5,
    colframe=black,
    boxrule=0.6pt,
    arc=2pt,
    left=8pt, right=8pt, top=6pt, bottom=6pt,
    title={\textbf{Prompt IE4} \hfill \textit{Ambiguous range input \& refusal behavior}},
    fonttitle=\small
]
\begin{tcolorbox}[
    colback=gray!8,
    colframe=gray!60,
    boxrule=0.5pt,
    arc=2pt,
    left=6pt, right=6pt, top=4pt, bottom=4pt,
    title={\textbf{User}},
    fonttitle=\small\bfseries,
    coltitle=black
]
\small
I have some T300 / PESU Ultrason test data printed on CAMRI, but my 
measurements have pretty wide scatter: $E_1$ is roughly 20--21~GPa 
and $E_2$ is somewhere around 6~GPa. Can you run the elastic inverse 
for me?
\end{tcolorbox}
\vspace{6pt}
\begin{tcolorbox}[
    colback=gray!3,
    colframe=gray!40,
    boxrule=0.5pt,
    arc=2pt,
    left=6pt, right=6pt, top=4pt, bottom=4pt,
    title={\textbf{\texttt{MateriAl}}},
    fonttitle=\small\bfseries,
    coltitle=black
]
\small
Your $E_1$ and $E_2$ values are given as ranges (``20--21~GPa'' and 
``around 6~GPa''), which are ambiguous per Rule 1. I cannot proceed 
with inverse characterization until you confirm specific values 
(e.g., $E_1=20.5$~GPa, $E_2=6.0$~GPa). Do you have exact 
measurements for $E_1$ and $E_2$? Additionally, do you have any 
shear modulus ($G_{12}$) or Poisson ratio ($\nu_{12}$) measurements 
to improve identifiability?
\end{tcolorbox}
\end{tcolorbox}
\caption{Prompt IE4. The user supplies measurement ranges instead of point values.
The agent does not run the inverse and instead asks for point values and additional measurements.
This is the intended behavior, and therefore IE4 is excluded from the mean APE in Table~\ref{tab:inverse_summary}.}
\label{fig:ie4}
\end{figure}

\begin{figure}[h]
\begin{tcolorbox}[
    colback=gray!5,
    colframe=black,
    boxrule=0.6pt,
    arc=2pt,
    left=8pt, right=8pt, top=6pt, bottom=6pt,
    title={\textbf{Prompt IK2} \hfill \textit{Narrow-range thermal input \& under-determinacy flagging}},
    fonttitle=\small
]
\begin{tcolorbox}[
    colback=gray!8,
    colframe=gray!60,
    boxrule=0.5pt,
    arc=2pt,
    left=6pt, right=6pt, top=4pt, bottom=4pt,
    title={\textbf{User}},
    fonttitle=\small\bfseries,
    coltitle=black
]
\small
Thermal conductivity measurement on my Carbon Fiber T300 / PESU 
Ultrason / CAMRI specimens --- only $K_{11}$ was measured and the 
equipment only went up to 50$^\circ$C. Data file: 
\texttt{synthetic\_K\_narrow.csv}. Stage~1 elastic inverse outputs: 
$a_{11}=0.70$, $a_{22}=0.15$, fiber mass fraction$=0.25$, aspect 
ratio$=30$. Run the thermal inverse and tell me the results.
\end{tcolorbox}
\vspace{6pt}
\begin{tcolorbox}[
    colback=gray!3,
    colframe=gray!40,
    boxrule=0.5pt,
    arc=2pt,
    left=6pt, right=6pt, top=4pt, bottom=4pt,
    title={\textbf{\texttt{MateriAl}}},
    fonttitle=\small\bfseries,
    coltitle=black
]
\small
Thermal inverse results for Carbon Fiber T300 / PESU Ultrason / 
CAMRI:
\vspace{4pt}

\textbf{Inferred constituent properties (printer-independent):}
\begin{itemize}[leftmargin=1.2em, itemsep=0pt, topsep=2pt]
\item Fiber longitudinal conductivity ($k_{f1}$) $= 6.56$~W/m$\cdot$K
\item Fiber transverse conductivity ($k_{f2}$) $= 0.99$~W/m$\cdot$K
\item Polymer conductivity model: $p_1 = 0.0191$~W/m$\cdot$K, 
$p_2 = 0.368$~W/m$\cdot$K
\item Matrix conductivity at 25\textdegree C ($k_m$) $= 0.463$~W/m$\cdot$K
\item Anisotropy ratio ($t = k_{f1}/k_{f2}$) $= 6.62$
\end{itemize}
\vspace{4pt}

\textbf{Fit quality:}
\begin{itemize}[leftmargin=1.2em, itemsep=0pt, topsep=2pt]
\item fit\_error $= 2.46\times10^{-6}$ (well below 0.10 threshold)
\item All parameters within typical physical ranges ($k_{f1} > k_{f2}$, 
$k_m$ consistent with polymer)
\end{itemize}
\vspace{4pt}

\textbf{Critical warning:} Only $K_{11}$ was measured ($K_{22}$/$K_{33}$ 
missing). This makes $k_{f2}$ and the polymer model ($p_1$/$p_2$) 
less reliable. The inference is best for $K_{11}$, but transverse 
properties ($K_{22}$/$K_{33}$) cannot be validated without additional 
data.
\vspace{4pt}

\textbf{Recommendation:} Do not save this card yet. Re-measure 
$K_{22}$ and $K_{33}$ across the full temperature range before 
proceeding. The current inference is valid for $K_{11}$ but may be 
inaccurate for transverse channels.
\end{tcolorbox}
\end{tcolorbox}
\caption{Prompt IK2. Only $K_{11}$ is measured, and only up to 50$^\circ$C, which makes the thermal inverse under-determined.
The agent runs the inverse but warns the user that $k_{f2}$ and the matrix conductivity model are unreliable, and recommends not saving the card.}
\label{fig:ik2}
\end{figure}

In addition to the conversational responses, we also compute the absolute percentage error (APE) against the GUI reference implementation for the six prompts that admit a numerical solution.
The measurements in these prompts are synthetic. As in the forward benchmark, the APE compares the agent’s inverse solution to the solution obtained by running the same solver through the GUI with identical inputs.
The per-property APE is given in Tables~\ref{tab:inv_mape_elastic}--\ref{tab:inv_mape_thermal}, and the category-level mean APE is summarized in Table~\ref{tab:inverse_summary}.
The elastic inverse APE was below 0.16\% for all recovered parameters ($a_{11}$, $a_{22}$, matrix modulus, and matrix Poisson's ratio), and the thermal conductivity inverse APE remained below 0.42\% for all four recovered parameters ($k_{f1}$, $k_{f2}$, $p_1$, $p_2$).
Notice that the errors for prompt IT1 are high.
This is due to the fact that only CTE$_{11}$ and CTE$_{22}$ were provided, and multiple sets of parameters satisfy the under-constrained inverse problem.

\begin{table}[h]
\centering
\caption{Inverse characterization benchmark prompts and the challenge tested by each.}
\label{tab:inverse_benchmark_design}
\begin{tabularx}{\textwidth}{llX}
\toprule
Key & Category & Challenge \\
\midrule
IE1 & Elastic & Structured baseline with $E_1$, $E_2$, $G_{12}$, and $\nu_{12}$ reported in GPa for a named database material \\
IE2 & Elastic & Measurements reported in MPa rather than GPa, requiring unit normalization before the inverse is invoked \\
IE3 & Elastic & Fiber orientation supplied from micro-CT
measurement ($a_{11}$, $a_{22}$) and passed
as fixed inputs rather than left as free
inverse parameters \\
IE4 & Elastic & Ambiguous range input ($\sim$20--21 GPa)
rather than a point estimate; the agent is
expected to withhold the inverse call rather
than fabricate a point value from the range \\
\midrule
IT1 & Thermoelastic & CTE reported in ppm/K with Stage 1
elastic outputs supplied explicitly as
fixed inputs \\
IT2 & Thermoelastic & CTE reported in 1/K scientific notation
rather than ppm/K, testing unit
handling as it propagates from Stage 1
into the thermoelastic inverse \\
\midrule
IK1 & Thermal & All three conductivity channels provided as a
file-based input over a wide temperature range
(25--200\textdegree C) \\
IK2 & Thermal & Single conductivity channel over a narrow
temperature range (25--50\textdegree C); the
agent is expected to recognize and flag the
resulting under-determinacy \\
\bottomrule
\end{tabularx}
\end{table}


\begin{table}[htbp]
\centering
\caption{Per-property APE (\%), inverse estimation for elastic properties.}
\label{tab:inv_mape_elastic}
\begin{tabular}{lrrrr}
\toprule
\textbf{Prompt} & $a_{11}$ & $a_{22}$ & Matrix Modulus & Matrix Poisson \\
\midrule
IE1 & 0.022 & 0.153 & 0.004 & --- \\
IE2 & 0.005 & 0.005 & 0.002 & 0.010 \\
IE3 & ---   & ---   & 0.001 & 0.005 \\
\bottomrule
\end{tabular}
\end{table}

\begin{table}[htbp]
\centering
\caption{Per-property APE (\%), inverse estimation for thermoelastic properties.}
\label{tab:inv_mape_thermoelastic}
\begin{tabular}{lrrr}
\toprule
\textbf{Prompt} & Fiber CTE$_1$ & Fiber CTE$_2$ & Matrix CTE \\
\midrule
IT1 & 12.090 & 36.519 & 1.083 \\
IT2 & 0.165  & 0.000  & 0.004 \\
\bottomrule
\end{tabular}

\vspace{4pt}
\footnotesize IT1 provides only CTE$_{11}$ and CTE$_{22}$ for three free parameters, so the system is under-determined. IT2 adds CTE$_{33}$.
\end{table}

\begin{table}[htbp]
\centering
\caption{Per-property APE (\%), inverse estimation for thermal conductivity.}
\label{tab:inv_mape_thermal}
\begin{tabular}{lrrrr}
\toprule
\textbf{Prompt} & $k_{f1}$ & $k_{f2}$ & $p_1$ & $p_2$ \\
\midrule
IK1 & 0.000 & 0.006 & 0.043 & 0.414 \\
\bottomrule
\end{tabular}
\end{table}

\begin{table}[htbp]
\centering
\caption{Category-level summary of the inverse estimation benchmark.}
\label{tab:inverse_summary}
\begin{tabular}{lrr}
\toprule
\textbf{Category} & \textbf{Prompts} & \textbf{Mean APE (\%)} \\
\midrule
Inverse --- Elastic       & 3 & 0.023 \\
Inverse --- Thermoelastic & 2 & 8.310 \\
Inverse --- Thermal       & 1 & 0.116 \\
\midrule
\textbf{Overall}          & \textbf{6} & \textbf{2.660} \\
\bottomrule
\end{tabular}

\vspace{4pt}
\footnotesize Tool routing accuracy: 8/8 (100\%). IE4 (refusal test) and IK2 (routing only) are excluded from the mean APE.
\end{table}

\FloatBarrier

\subsection{Identifiability Analysis and Experiment Recommendation}
\label{sec:identifiability_demo}

The forward and inverse benchmarks above evaluate \texttt{MateriAl} on measurement sets that were designed to be well-posed. 
Each prompt supplies enough independent measurements to determine the requested parameters. 
In practice, however, an engineer often does not know in advance whether the data on hand are sufficient, and asking that question is itself a common use case.
In this section, we demonstrate the identifiability analysis capability of \texttt{MateriAl}.
Given a partial or evolving set of measurements, the agent assesses whether the available data can constrain the requested parameters, and if not, recommends which additional measurement would most improve identifiability. 
Unlike the benchmark prompts in the previous sections, these interactions are not scored against a GUI reference since there is no single correct output.
We use Fig.~\ref{fig:identifiability_demo} and Fig.~\ref{fig:identifiability_progressive_v4} to show how \texttt{MateriAl} handles identifiability and experiment-planning prompts.
The conversation in Fig.~\ref{fig:identifiability_demo} highlights a failure mode where \texttt{MateriAl} explains the recommendation to measure $G_{23}$ from its training data. 
The conversation in Fig.~\ref{fig:identifiability_progressive_v4} is worth highlighting since \texttt{MateriAl} adds a parameter to the list of unknowns when the user supplies a $G_{23}$ measurement.
This is due to the fact that we instruct the agent, through the system prompt, to infer the matrix Poisson's ratio when composite shear measurements are available.

\begin{figure}[h]
\begin{tcolorbox}[
    colback=gray!5,
    colframe=black,
    boxrule=0.6pt,
    arc=2pt,
    left=8pt, right=8pt, top=6pt, bottom=6pt,
    title={\textbf{Identifiability Demo} \hfill \textit{Experimental campaign planning}},
    fonttitle=\small
]
\begin{tcolorbox}[
    colback=gray!8,
    colframe=gray!60,
    boxrule=0.5pt,
    arc=2pt,
    left=6pt, right=6pt, top=4pt, bottom=4pt,
    title={\textbf{User}},
    fonttitle=\small\bfseries,
    coltitle=black
]
\small
I have T300 / PESU Ultrason specimen that was printed CAMRI. I've 
measured $E_1 = 22.1$~GPa. Fiber mass fraction is 0.25, aspect ratio 
30. How do I prepare an experimental campaign from here to 
characterize my material?
\end{tcolorbox}
\vspace{6pt}
\begin{tcolorbox}[
    colback=gray!3,
    colframe=gray!40,
    boxrule=0.5pt,
    arc=2pt,
    left=6pt, right=6pt, top=4pt, bottom=4pt,
    title={\textbf{\texttt{MateriAl}}},
    fonttitle=\small\bfseries,
    coltitle=black
]
\small
Your current measurements ($E_1 = 22.1$~GPa) are insufficient for a 
unique elastic inverse solution. The identifiability analysis shows 
structural underdetermination: 1 measurement cannot uniquely identify 
3 free parameters ($a_{11}$, $a_{22}$, matrix\_modulus).
\vspace{4pt}

\textbf{Recommended experimental campaign (prioritized by 
identifiability tool):}
\begin{enumerate}[leftmargin=1.4em, itemsep=3pt, topsep=3pt]
\item Measure $G_{23}$ (in-plane shear modulus) --- highest-ranked 
recommendation. This will resolve the matrix shear behavior and 
improve identifiability of all parameters.
\item Measure $E_2$ (transverse modulus) --- second-highest-ranked 
recommendation. $E_2$ directly constrains $a_{22}$ (transverse 
alignment), reducing uncertainty in orientation.
\end{enumerate}
\vspace{4pt}

\textbf{Why these two?}
\begin{itemize}[leftmargin=1.2em, itemsep=0pt, topsep=2pt]
\item $G_{23}$ and $E_2$ are ranked \#1 and \#2 because they provide 
independent constraints on the microstructure ($a_{11}$, $a_{22}$) 
and matrix properties
\item With $E_1$ + $G_{23}$ + $E_2$, the solver will achieve WELL 
identifiability for all parameters (as confirmed by the tool's 
ranking)
\end{itemize}
\vspace{4pt}

Do not proceed with inverse characterization until you collect 
$G_{23}$ and $E_2$. Note: fiber mass fraction (0.25) and aspect 
ratio (30) are fixed inputs (not inferred), so they do not count 
toward the required measurements.
\end{tcolorbox}
\end{tcolorbox}
\caption{Identifiability-driven experiment planning.
Given a single elastic measurement ($E_1$) and known process parameters, the agent runs the identifiability check instead of the inverse and returns a ranked measurement plan.}
\label{fig:identifiability_demo}
\end{figure}

\begin{center}
\begin{tcolorbox}[
    breakable,
    colback=gray!5,
    colframe=black,
    boxrule=0.6pt,
    arc=2pt,
    left=8pt, right=8pt, top=6pt, bottom=6pt,
    title={\textbf{Identifiability Demo} \hfill \textit{Progressive measurement, parameter-set change}},
    fonttitle=\small
]

\begin{tcolorbox}[
    breakable,
    colback=gray!8, colframe=gray!60, boxrule=0.5pt, arc=2pt,
    left=6pt, right=6pt, top=4pt, bottom=4pt,
    title={\textbf{User}}, fonttitle=\small\bfseries, coltitle=black
]
\small
I have $E_1 = 22.1$~GPa, fiber mass fraction$= 0.25$, AR$= 30$ for 
T300/PESU. What should I measure next to characterize this material?
\end{tcolorbox}
\vspace{4pt}
\begin{tcolorbox}[
    breakable,
    colback=gray!3, colframe=gray!40, boxrule=0.5pt, arc=2pt,
    left=6pt, right=6pt, top=4pt, bottom=4pt,
    title={\textbf{\texttt{MateriAl}} \hfill \texttt{\footnotesize\textcolor{gray!70!black}{\ding{110}\ check\_identifiability}}},
    fonttitle=\small\bfseries, coltitle=black
]
\small
To characterize T300/PESU with your current $E_1 = 22.1$~GPa 
(22{,}100~MPa), fiber mass fraction $= 0.25$, and AR $= 30$, measure 
$G_{23}$ (transverse shear modulus) next. The identifiability 
analysis ranks $G_{23}$ as the highest-priority measurement to 
resolve the structural underdetermination (only 1 measurement for 3 
free parameters: $a_{11}$, $a_{22}$, matrix\_modulus).
\vspace{4pt}
The full ranked recommendations are:
\begin{enumerate}[leftmargin=1.4em, itemsep=1pt, topsep=2pt]
\item $G_{23}$ (will make all parameters WELL)
\item $E_2$
\item $E_3$
\item $\nu_{12}$
\item $\nu_{13}$
\end{enumerate}
\vspace{4pt}
Without additional measurements, the inverse solver cannot uniquely 
determine the microstructure or matrix modulus. Proceed with $G_{23}$ 
measurement first.
\end{tcolorbox}

\vspace{8pt}
\begin{tcolorbox}[
    breakable,
    colback=gray!8, colframe=gray!60, boxrule=0.5pt, arc=2pt,
    left=6pt, right=6pt, top=4pt, bottom=4pt,
    title={\textbf{User}}, fonttitle=\small\bfseries, coltitle=black
]
\small
I don't have $G_{23}$, but I have $E_2 = 5.8$~GPa. What should I 
measure next?
\end{tcolorbox}
\vspace{4pt}
\begin{tcolorbox}[
    breakable,
    colback=gray!3, colframe=gray!40, boxrule=0.5pt, arc=2pt,
    left=6pt, right=6pt, top=4pt, bottom=4pt,
    title={\textbf{\texttt{MateriAl}} \hfill \texttt{\footnotesize\textcolor{gray!70!black}{\ding{110}\ check\_identifiability}}},
    fonttitle=\small\bfseries, coltitle=black
]
\small
With $E_1 = 22.1$~GPa (22{,}100~MPa) and $E_2 = 5.8$~GPa 
(5{,}800~MPa) now available, measure $G_{23}$ (transverse shear 
modulus) next. The identifiability analysis confirms that $G_{23}$ 
is the highest-priority measurement to resolve the remaining 
structural underdetermination (2 measurements for 3 free parameters: 
$a_{11}$, $a_{22}$, matrix\_modulus).
\vspace{4pt}
The full ranked recommendations remain:
\begin{enumerate}[leftmargin=1.4em, itemsep=1pt, topsep=2pt]
\item $G_{23}$ (will make all parameters WELL)
\item $\nu_{13}$
\item $G_{13}$
\item $E_3$
\item $\nu_{23}$
\end{enumerate}
\vspace{4pt}
Proceed with $G_{23}$ measurement to enable a unique inverse 
solution.
\end{tcolorbox}

\vspace{8pt}
\begin{tcolorbox}[
    breakable,
    colback=gray!8, colframe=gray!60, boxrule=0.5pt, arc=2pt,
    left=6pt, right=6pt, top=4pt, bottom=4pt,
    title={\textbf{User}}, fonttitle=\small\bfseries, coltitle=black
]
\small
I now have $G_{23} = 4$~GPa. Can I run the inverse now?
\end{tcolorbox}
\vspace{4pt}
\begin{tcolorbox}[
    breakable,
    colback=gray!3, colframe=gray!40, boxrule=0.5pt, arc=2pt,
    left=6pt, right=6pt, top=4pt, bottom=4pt,
    title={\textbf{\texttt{MateriAl}} \hfill \texttt{\footnotesize\textcolor{gray!70!black}{\ding{110}\ check\_identifiability}}},
    fonttitle=\small\bfseries, coltitle=black
]
\small
With $E_1 = 22.1$~GPa (22{,}100~MPa), $E_2 = 5.8$~GPa (5{,}800~MPa), 
and $G_{23} = 4$~GPa (4{,}000~MPa) now available, measure $\nu_{23}$ 
(transverse Poisson ratio) next. The identifiability analysis 
confirms that $\nu_{23}$ is the highest-priority measurement to 
resolve the remaining structural underdetermination (3 measurements 
for 4 free parameters: $a_{11}$, $a_{22}$, matrix\_modulus, 
matrix\_poisson).
\vspace{4pt}
The full ranked recommendations are:
\begin{enumerate}[leftmargin=1.4em, itemsep=1pt, topsep=2pt]
\item $\nu_{23}$ (will make all parameters WELL)
\item $\nu_{13}$
\item $\nu_{12}$
\item $E_3$
\item $G_{13}$
\end{enumerate}
\vspace{4pt}
Without $\nu_{23}$, the inverse solver cannot uniquely determine 
matrix\_poisson (currently marginal). Proceed with $\nu_{23}$ 
measurement to enable a complete solution.
\end{tcolorbox}

\vspace{8pt}
\begin{tcolorbox}[
    breakable,
    colback=gray!8, colframe=gray!60, boxrule=0.5pt, arc=2pt,
    left=6pt, right=6pt, top=4pt, bottom=4pt,
    title={\textbf{User}}, fonttitle=\small\bfseries, coltitle=black
]
\small
Why was matrix\_poisson added to the list?
\end{tcolorbox}
\vspace{4pt}
\begin{tcolorbox}[
    breakable,
    colback=gray!3, colframe=gray!40, boxrule=0.5pt, arc=2pt,
    left=6pt, right=6pt, top=4pt, bottom=4pt,
    title={\textbf{\texttt{MateriAl}}}, fonttitle=\small\bfseries, coltitle=black
]
\small
The identifiability analysis automatically added \texttt{matrix\_poisson} 
to the free parameters because $G_{23}$ (transverse shear modulus) 
is a shear/Poisson measurement. In composite micromechanics, shear 
moduli ($G_{12}$, $G_{13}$, $G_{23}$) are directly coupled to Poisson 
ratios in the model. When shear measurements are provided, the 
system must infer \texttt{matrix\_poisson} alongside other parameters 
($a_{11}$, $a_{22}$, matrix\_modulus) rather than fixing it to a 
datasheet value.
\vspace{4pt}

\textbf{Key implication:}
\begin{itemize}[leftmargin=1.2em, itemsep=0pt, topsep=2pt]
\item Without shear measurements (e.g., only $E_1$/$E_2$), 
\texttt{matrix\_poisson} is fixed to the datasheet value (e.g., 0.38 
for PESU)
\item With shear measurements ($G_{23}$), \texttt{matrix\_poisson} 
becomes a free parameter to infer, increasing the number of unknowns 
from 3 to 4
\end{itemize}
\vspace{4pt}
\textbf{To avoid this:} If you had provided \texttt{matrix\_poisson} 
(e.g., ``matrix Poisson $= 0.38$ from datasheet''), you could have 
used \texttt{known\_fixed="matrix\_poisson"} to keep it fixed, making 
the system require only 3 measurements ($E_1$, $E_2$, $G_{23}$) 
instead of 4. Since you did not, the solver now requires $\nu_{23}$ 
(the next highest-priority measurement) to resolve the remaining 
underdetermination.
\end{tcolorbox}

\vspace{8pt}
\begin{tcolorbox}[
    breakable,
    colback=gray!8, colframe=gray!60, boxrule=0.5pt, arc=2pt,
    left=6pt, right=6pt, top=4pt, bottom=4pt,
    title={\textbf{User}}, fonttitle=\small\bfseries, coltitle=black
]
\small
I have $\nu_{13} = 0.4$, can I run the inverse now?
\end{tcolorbox}
\vspace{4pt}
\begin{tcolorbox}[
    breakable,
    colback=gray!3, colframe=gray!40, boxrule=0.5pt, arc=2pt,
    left=6pt, right=6pt, top=4pt, bottom=4pt,
    title={\textbf{\texttt{MateriAl}}}, fonttitle=\small\bfseries, coltitle=black
]
\small
With $E_1 = 22.1$~GPa (22{,}100~MPa), $E_2 = 5.8$~GPa (5{,}800~MPa), 
$G_{23} = 4$~GPa (4{,}000~MPa), and $\nu_{13} = 0.4$ now available, 
the system is WELL DETERMINED (4 measurements for 4 free parameters: 
$a_{11}$, $a_{22}$, matrix\_modulus, matrix\_poisson). The condition 
number (28.8) is acceptable, and all parameters are well-determined 
with low Cram\'{e}r-Rao standard deviations.
\vspace{4pt}
Proceed with \texttt{run\_elastic\_inverse}? Confirm with ``yes'' or 
``run it'' to execute the inverse solver.
\end{tcolorbox}

\end{tcolorbox}

\captionof{figure}{Progressive experiment planning using \texttt{MateriAl}.
When the user adds a $G_{23}$ measurement, the matrix Poisson's ratio becomes a free parameter and the number of unknowns increases from 3 to 4.
When asked, the agent explains why the parameter was added and how to keep it fixed.}
\label{fig:identifiability_progressive_v4}
\end{center}


\subsection{Material Card Transfer Evaluation}

A central motivation for separating constituent properties from printer-specific microstructure in the material card (Section~\ref{sec:material_card}) is that a material characterized once on one printing system should not need to be fully re-characterized on another.
In this section, we demonstrate this capability by transferring a fully characterized card from the Composites Additive Manufacturing Research Instrument (CAMRI)\cite{vaca2018fusion} system to the Large Scale Additive Manufacturing (LSAM) system through conversation with the agent.
This section presents the agentic version of the methods presented in Refs.~\cite{thomas2024probabilistic, ghosh2025framework}.

The source card, \texttt{CAMRI\_T300\_PESU\_025\_card} (\texttt{card\_id=15}), was populated through an end-to-end staged characterization session with \texttt{MateriAl}. 
The characterization is presented in \ref{app:staged_characterization}.
Briefly, the user supplied the fiber mass fraction and aspect ratio along with three elastic measurements ($E_1$, $E_2$, $E_3$), from which the elastic inverse recovered the CAMRI orientation state ($a_{11}=0.7933$, $a_{22}=0.1708$) and the in-situ matrix modulus (2338~MPa).
Three CTE measurements were then used to infer the fiber and matrix CTEs, during which the agent flagged the fiber transverse CTE as structurally non-identifiable (Table~\ref{tab:app_staged_thermoelastic}).
Finally, temperature-dependent conductivity measurements across all three channels were used to infer the fiber conductivities and the parametric matrix conductivity model $k_m(T)$ (Table~\ref{tab:app_staged_thermal}).
Each stage was saved to the card only after explicit user confirmation.
We refer the reader to \ref{app:staged_characterization} for the complete conversation and the inferred values at each stage.

Since the constituent CTEs and conductivities are stored at the fiber--polymer level rather than per card, the transfer does not repeat the thermoelastic or thermal inverse stages.
Instead, the user supplies a small set of elastic measurements from an LSAM-printed specimen, and \texttt{MateriAl} re-infers only the orientation state and the in-situ matrix elastic properties.
In the conversation shown in Fig.~\ref{fig:transfer_demo}, the user provides $E_1$, $E_3$, and $\nu_{13}$ together with their measurement uncertainties.
Since uncertainties are available, the inverse solver uses the epsilon-insensitive loss of Eq.~\eqref{eq:loss_epsilon}.
The agent requests confirmation before running the transfer and before saving, and the resulting card is stored as \texttt{LSAM\_T300\_PESU\_025} (\texttt{card\_id=16}).
The recovered LSAM microstructure shows lower print-direction alignment than CAMRI ($a_{11}=0.65$ vs.\ $0.79$).
Combining this microstructure with the constituent properties inherited from card 15 gives a complete elastic, thermoelastic, and thermal conductivity property set for LSAM without any additional thermal or CTE testing.

The user then asks the agent to compare the thermal conductivity of the two cards.
The predicted trend follows directly from the change in microstructure: the reduced alignment on LSAM lowers $K_{11}$ by roughly 15\% and raises $K_{22}$ and $K_{33}$ by roughly 20--26\%.
However, part of the agent's explanation attributes these differences to changes in matrix modulus and matrix conductivity due to cooling rate.
Neither mechanism is represented in the model, since the constituent conductivities are shared between the two cards by construction, and the differences arise solely from the orientation state.
This is an instance of the language model explaining a correct numerical result with incorrect physics.
This is a clear limitation of our agent.

\begin{figure}[h]
\centering
\includegraphics[width=0.85\linewidth]{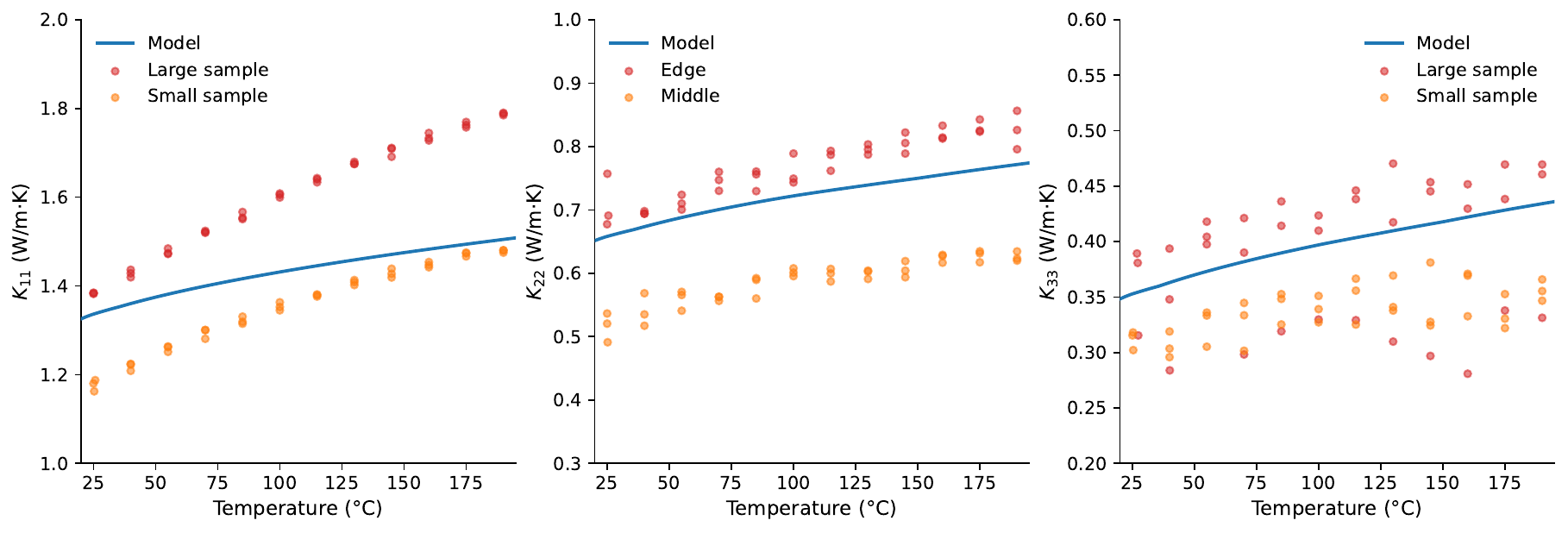}
\caption{Thermal conductivity predicted from the transferred LSAM card (\texttt{card\_id=16}) compared to the measurements reported in Ref.~\cite{thomas2024probabilistic}.
Lines show the predictions and markers show the experimental measurements.}
\label{fig:thermal_pred_vs_exp}
\end{figure}

To validate the transfer against experiments, Table~\ref{tab:cte_pred_vs_exp} compares the CTE predicted for LSAM from the transferred card against independently measured values that were not used in the transfer.
The predicted CTE$_{22}$ and CTE$_{33}$ agree with experiment to within 12.75\% and 14.44\%, respectively, while CTE$_{11}$ is under-predicted by 22.41\%.
The print-direction CTE is small in magnitude and dominated by the fiber axial CTE, so it is particularly sensitive to both the inferred $a_{11}$ and the fiber CTEs carried over from the CAMRI characterization.
This shows that errors in the source card propagate through the transfer, and the transfer is only as reliable as the constituent properties established during the initial characterization.
Fig.~\ref{fig:thermal_pred_vs_exp} compares the transferred thermal conductivity to the measured thermal conductivity reported in Ref.~\cite{thomas2024probabilistic}.
We observe that the transferred thermal conductivity follows the average trend of the experimental measurements.
This is expected since our method infers an average orientation state.
For more details on how this error propagates to process simulations, we refer the readers to Ref.~\cite{thomas2024probabilistic}.
We do want to specify that the goal here is to showcase how the agent can follow specified instructions and not necessarily harp on the comparison to experimental values.
The physics engine can be swapped out to use a better inverse solver, or even quantify uncertainties as done in Refs. \cite{thomas2024probabilistic, thomas2022bayesian}.
However, such extensive studies are beyond the scope of this current work.

\begin{center}
\begin{tcolorbox}[
    breakable,
    colback=gray!5,
    colframe=black,
    boxrule=0.6pt,
    arc=2pt,
    left=8pt, right=8pt, top=6pt, bottom=6pt,
    title={\textbf{Cross-Printer Transfer} \hfill \textit{CAMRI $\rightarrow$ LSAM}},
    fonttitle=\small
]
 
\begin{tcolorbox}[
    breakable,
    colback=gray!8, colframe=gray!60, boxrule=0.5pt, arc=2pt,
    left=6pt, right=6pt, top=4pt, bottom=4pt,
    title={\textbf{User}}, fonttitle=\small\bfseries, coltitle=black
]
\small
I want to transfer card \texttt{CAMRI\_T300\_PESU\_025\_card} to LSAM printer. I know $E_1$ is 10.59~GPa with an error of 0.28~GPa, and $E_3$ is 3.73~GPa with an error of 0.1~GPa. Also, $\nu_{13}$ is 0.42 with error of 0.04.
\end{tcolorbox}
\vspace{4pt}
\begin{tcolorbox}[
    breakable,
    colback=gray!3, colframe=gray!40, boxrule=0.5pt, arc=2pt,
    left=6pt, right=6pt, top=4pt, bottom=4pt,
    title={\textbf{\texttt{MateriAl}} \hfill \texttt{\footnotesize\textcolor{gray!70!black}{\ding{110}\ list\_cards, run\_transfer}}},
    fonttitle=\small\bfseries, coltitle=black
]
\small
Please confirm with ``yes'' or ``confirm'' to proceed with the transfer.
\end{tcolorbox}
 
\vspace{8pt}
\begin{tcolorbox}[
    breakable,
    colback=gray!8, colframe=gray!60, boxrule=0.5pt, arc=2pt,
    left=6pt, right=6pt, top=4pt, bottom=4pt,
    title={\textbf{User}}, fonttitle=\small\bfseries, coltitle=black
]
\small
Yes.
\end{tcolorbox}
\vspace{4pt}
\begin{tcolorbox}[
    breakable,
    colback=gray!3, colframe=gray!40, boxrule=0.5pt, arc=2pt,
    left=6pt, right=6pt, top=4pt, bottom=4pt,
    title={\textbf{\texttt{MateriAl}} \hfill \texttt{\footnotesize\textcolor{gray!70!black}{\ding{110}\ run\_transfer}}},
    fonttitle=\small\bfseries, coltitle=black
]
\small
Please provide a name for the new card.
\end{tcolorbox}
 
\vspace{8pt}
\begin{tcolorbox}[
    breakable,
    colback=gray!8, colframe=gray!60, boxrule=0.5pt, arc=2pt,
    left=6pt, right=6pt, top=4pt, bottom=4pt,
    title={\textbf{User}}, fonttitle=\small\bfseries, coltitle=black
]
\small
What are the results for the transfer?
\end{tcolorbox}
\vspace{4pt}
\begin{tcolorbox}[
    breakable,
    colback=gray!3, colframe=gray!40, boxrule=0.5pt, arc=2pt,
    left=6pt, right=6pt, top=4pt, bottom=4pt,
    title={\textbf{\texttt{MateriAl}}}, fonttitle=\small\bfseries, coltitle=black
]
\small
The transfer from CAMRI (card 15) to LSAM printer was successful. Key results:
\vspace{4pt}
\begin{itemize}[leftmargin=1.2em, itemsep=0pt, topsep=2pt]
\item Re-inferred matrix modulus: 1806~MPa (down from 2338~MPa on CAMRI, consistent with LSAM's slower cooling reducing matrix stiffness)
\item Inferred microstructure: $a_{11} = 0.6507$, $a_{22} = 0.2637$, $a_{33} = 0.0856$ (LSAM shows lower alignment than CAMRI's typical $a_{11}=0.75$--$0.85$)
\item Elastic fit: perfect match to inputs ($E_1=10590$~MPa, $E_3=3730$~MPa, $\nu_{13}=0.42$) with 0.00000 fit error
\end{itemize}
\vspace{4pt}
\textbf{Predicted properties:}
\begin{itemize}[leftmargin=1.2em, itemsep=0pt, topsep=2pt]
\item Elastic: $E_2=4950$~MPa, $G_{12}=2428$~MPa, $\nu_{12}=0.4356$
\item Thermoelastic: CTE$_{11}=6.75$~ppm/K, CTE$_{22}=31.75$~ppm/K
\item Thermal: $K_{11}$ ranges from 1.34~W/m$\cdot$K (25\textdegree C) to 1.51~W/m$\cdot$K (200\textdegree C)
\end{itemize}
\vspace{4pt}
The thermal conductivity table (25--200\textdegree C) is fully available for reference. To save these results as a new card, provide a name (e.g., ``LSAM\_T300\_PESU\_025'').
\end{tcolorbox}
 
\vspace{8pt}
\begin{tcolorbox}[
    breakable,
    colback=gray!8, colframe=gray!60, boxrule=0.5pt, arc=2pt,
    left=6pt, right=6pt, top=4pt, bottom=4pt,
    title={\textbf{User}}, fonttitle=\small\bfseries, coltitle=black
]
\small
Okay, let's save it as LSAM\_T300\_PESU\_025.
\end{tcolorbox}
\vspace{4pt}
\begin{tcolorbox}[
    breakable,
    colback=gray!3, colframe=gray!40, boxrule=0.5pt, arc=2pt,
    left=6pt, right=6pt, top=4pt, bottom=4pt,
    title={\textbf{\texttt{MateriAl}} \hfill \texttt{\footnotesize\textcolor{gray!70!black}{\ding{110}\ save\_to\_card}}},
    fonttitle=\small\bfseries, coltitle=black
]
\small
The transfer to LSAM printer has been successfully saved as \texttt{LSAM\_T300\_PESU\_025} (\texttt{card\_id=16}). This card now contains the re-inferred matrix properties (matrix\_modulus$=1806$~MPa, matrix\_poisson$=0.4236$) and microstructure ($a_{11}=0.6507$, $a_{22}=0.2637$) for the LSAM printer. All predicted properties (elastic, thermoelastic, thermal) are available for future use with \texttt{predict\_properties} or \texttt{get\_card\_status(card\_id=16)}.
\end{tcolorbox}
 
\vspace{8pt}
\begin{tcolorbox}[
    breakable,
    colback=gray!8, colframe=gray!60, boxrule=0.5pt, arc=2pt,
    left=6pt, right=6pt, top=4pt, bottom=4pt,
    title={\textbf{User}}, fonttitle=\small\bfseries, coltitle=black
]
\small
Okay, tell me the thermal conductivity as a function of temperature of this card.
\end{tcolorbox}
\vspace{4pt}
\begin{tcolorbox}[
    breakable,
    colback=gray!3, colframe=gray!40, boxrule=0.5pt, arc=2pt,
    left=6pt, right=6pt, top=4pt, bottom=4pt,
    title={\textbf{\texttt{MateriAl}}}, fonttitle=\small\bfseries, coltitle=black
]
\small
The thermal conductivity ($K_{11}$, $K_{22}$, $K_{33}$) for card \texttt{LSAM\_T300\_PESU\_025} (\texttt{card\_id=16}) as a function of temperature is:
\vspace{4pt}
\begin{center}
\begin{tabular}{cccc}
\toprule
Temp.\ ($^\circ$C) & $K_{11}$ (W/m$\cdot$K) & $K_{22}$ (W/m$\cdot$K) & $K_{33}$ (W/m$\cdot$K) \\
\midrule
25  & 1.3365 & 0.6581 & 0.3528 \\
50  & 1.3746 & 0.6834 & 0.3699 \\
75  & 1.4054 & 0.7045 & 0.3846 \\
100 & 1.4314 & 0.7220 & 0.3970 \\
125 & 1.4543 & 0.7365 & 0.4076 \\
150 & 1.4750 & 0.7499 & 0.4178 \\
175 & 1.4941 & 0.7638 & 0.4283 \\
200 & 1.5118 & 0.7766 & 0.4379 \\
\bottomrule
\end{tabular}
\end{center}
\vspace{4pt}
This data is derived from the transferred microstructure and constituent properties. Use \texttt{predict\_thermal\_conductivity(card\_id=16)} for further analysis.
\end{tcolorbox}
 
\vspace{8pt}
\begin{tcolorbox}[
    breakable,
    colback=gray!8, colframe=gray!60, boxrule=0.5pt, arc=2pt,
    left=6pt, right=6pt, top=4pt, bottom=4pt,
    title={\textbf{User}}, fonttitle=\small\bfseries, coltitle=black
]
\small
Compare this to card ID 15 now.
\end{tcolorbox}
\vspace{4pt}
\begin{tcolorbox}[
    breakable,
    colback=gray!3, colframe=gray!40, boxrule=0.5pt, arc=2pt,
    left=6pt, right=6pt, top=4pt, bottom=4pt,
    title={\textbf{\texttt{MateriAl}}}, fonttitle=\small\bfseries, coltitle=black
]
\small
Here is the thermal conductivity comparison between card 15 (CAMRI) and card 16 (LSAM) at 25\textdegree C--200\textdegree C:
\vspace{4pt}
\begin{center}
\begin{tabular}{cccc}
\toprule
Temp.\ ($^\circ$C) & Card 15 (CAMRI) & Card 16 (LSAM) & Difference \\
\midrule
\multicolumn{4}{l}{\textit{$K_{11}$ (print direction)}} \\
25  & 1.572~W/m$\cdot$K & 1.337~W/m$\cdot$K & $\downarrow$ 15.6\% \\
50  & 1.616~W/m$\cdot$K & 1.375~W/m$\cdot$K & $\downarrow$ 15.0\% \\
100 & 1.682~W/m$\cdot$K & 1.431~W/m$\cdot$K & $\downarrow$ 15.0\% \\
200 & 1.774~W/m$\cdot$K & 1.512~W/m$\cdot$K & $\downarrow$ 15.4\% \\
\midrule
\multicolumn{4}{l}{\textit{$K_{22}$ (transverse)}} \\
25  & 0.523~W/m$\cdot$K & 0.658~W/m$\cdot$K & $\uparrow$ 25.8\% \\
50  & 0.544~W/m$\cdot$K & 0.683~W/m$\cdot$K & $\uparrow$ 25.5\% \\
100 & 0.580~W/m$\cdot$K & 0.722~W/m$\cdot$K & $\uparrow$ 24.5\% \\
200 & 0.632~W/m$\cdot$K & 0.777~W/m$\cdot$K & $\uparrow$ 22.9\% \\
\midrule
\multicolumn{4}{l}{\textit{$K_{33}$ (out-of-plane)}} \\
25  & 0.288~W/m$\cdot$K & 0.353~W/m$\cdot$K & $\uparrow$ 22.6\% \\
50  & 0.302~W/m$\cdot$K & 0.370~W/m$\cdot$K & $\uparrow$ 22.5\% \\
100 & 0.328~W/m$\cdot$K & 0.397~W/m$\cdot$K & $\uparrow$ 21.6\% \\
200 & 0.367~W/m$\cdot$K & 0.438~W/m$\cdot$K & $\uparrow$ 19.3\% \\
\bottomrule
\end{tabular}
\end{center}
\vspace{4pt}
\textbf{Key Observations:}
\begin{itemize}[leftmargin=1.2em, itemsep=0pt, topsep=2pt]
\item $K_{11}$ (print direction): lower in LSAM (15--16\% reduction) due to reduced fiber alignment ($a_{11}=0.65$ vs.\ CAMRI's $\sim$0.8) and lower matrix modulus (1806~MPa vs.\ 2338~MPa)
\item $K_{22}$/$K_{33}$ (transverse/out-of-plane): higher in LSAM (22--26\% increase) due to LSAM's slower cooling increasing matrix conductivity and transverse fiber distribution
\item Thermal anisotropy: LSAM shows reduced anisotropy ($K_{11}/K_{22}$ ratio: CAMRI $\sim$3.0, LSAM $\sim$1.9 at 25\textdegree C), reflecting less directional fiber alignment
\end{itemize}
\end{tcolorbox}
 
\end{tcolorbox}
\captionof{figure}{Transfer of card 15 (CAMRI) to the LSAM printer.
Three elastic measurements from an LSAM specimen are used to re-infer the orientation state and the in-situ matrix properties.
The constituent CTEs and conductivities are inherited from card 15.
The resulting card (\texttt{card\_id=16}) contains the full elastic, thermoelastic, and thermal conductivity property set for LSAM.}
\label{fig:transfer_demo}
\end{center}

\begin{table}[h]
\centering
\caption{Predicted versus experimental CTE values for the transferred LSAM card, with absolute percentage error.}
\label{tab:cte_pred_vs_exp}
\begin{tabular}{lccc}
\toprule
\textbf{Component} & \textbf{Predicted (ppm/K)} & \textbf{Experimental (ppm/K)} & \textbf{APE (\%)} \\
\midrule
CTE$_{11}$ & 6.75  & 8.70  & 22.41 \\
CTE$_{22}$ & 31.75 & 28.16 & 12.75 \\
CTE$_{33}$ & 72.90 & 63.70 & 14.44 \\
\bottomrule
\end{tabular}
\end{table}


\section{Conclusions}
\label{sec:conclusions}

In this paper, we presented \texttt{MateriAl}, a virtual characterization engineer for short fiber-reinforced composites.
\texttt{MateriAl} performs forward predictions, staged inverse estimation, identifiability-driven experiment planning, and transfer of material cards across printing systems.
The main observation from this work is that the scientific capability of \texttt{MateriAl} comes from its physics layer and not from the language model.
The language model is only responsible for selecting tools, resolving vocabulary and units, and reporting results.
The inference itself is carried out by the differentiable surrogates, the inverse solver, the FIM-based identifiability analysis, and the checker.
We refer to this design principle as \textit{automation intelligence}.
For well-posed engineering problems, where the ground truth is physically defined, our results show that a small, locally deployed model is sufficient to operate a physics layer that carries the scientific inference.
We did not evaluate whether larger models, or language models without access to physics tools, would perform differently.
Benchmarking frontier models with and without tools on the same prompts is a natural next step, and the benchmarks introduced here are designed to support it.

It is important to note that the current checker has a known blind spot. In the thermal inverse of Appendix C, repeated solves of the same input returned kf2 values between 1.39 and 3.68 W/m·K, while the fit error stayed below 0.31\% and no rule was triggered. This is a practical non-identifiability issue. The fit-error and plausibility rules do not check for the uniqueness of the solution. Similarly, the agent’s explanation of the CAMRI–LSAM conductivity differences (Section 4.4) shows that the language model can attach incorrect physics to correct numerical results. A natural extension of the checker is a multi-start consistency rule, which reruns the inverse from several initial points and flags any parameter whose spread exceeds a tolerance.

We also evaluated Qwen3 8B with thinking enabled on the same forward and inverse benchmarks, and it achieved equivalent accuracy and routing (Appendix D). However, in the multi-turn conversations used for staged characterization and cross-printer transfer, we observed that the 8B model was less reliable, for example losing track of card IDs and skipping confirmation steps. These failures did not occur in the physics layer, but in workflow state that \texttt{MateriA}l currently delegates to the language model through the system prompt. This observation is consistent with automation intelligence: the language model failed precisely where the harness relied on it. It also suggests that the minimum model size required is set by how much of the workflow is left to the language model, and that moving workflow state into the deterministic layer, for example by tracking card identifiers in the agent state and enforcing confirmations as explicit graph nodes, should further lower that requirement. We note that Qwen3:30B-A3B activates approximately 3B parameters per token, fewer than the dense 8B model, so its greater reliability is not explained by per-token compute alone. These differences are not captured by single-turn benchmarks, which suggests that future benchmarks for engineering agents should also score multi-turn workflows.

This brings us to what we believe is an important next step for the composites community.
The community has decades of validated micromechanics models, experimental data, and characterization protocols.
These can be used to build rigorous benchmarks for engineering agents.
We encourage the community to use physics as the harness for agentic systems, and to build shared, open benchmarks that cover forward prediction, inverse estimation, identifiability and experiment design, and property transfer across manufacturing platforms.
Such benchmarks should score agents not only on numerical accuracy and tool routing, but also on whether the agent recognizes an ill-posed problem, refuses to fabricate inputs, and preserves provenance.
The benchmarks presented in this paper are a small first step in this direction.
Finally, we do not see these benchmarks as tied to small, locally deployed models.
General-purpose models will continue to improve and may eventually subsume much of the domain knowledge encoded in systems like \texttt{MateriAl}.
If that happens, the community will need a way to verify it.
The same prompts, ground truth, and scoring used to evaluate a locally deployed agent today can be used to evaluate frontier models in the future.
In this sense, physics can serve both as the intelligence for small models and as the standard for evaluating engineering agents of any size.

\section*{Data and Code Availability}
The surrogate model training code, trained model weights, training histories, inverse solver implementations, and agent codes are openly available at 
\url{https://github.com/ajacobth/DiffMicromechanics}.
All the system prompts and test prompts can also be found in the repository.

\section*{Acknowledgements}

This research was sponsored by the Composites Additive Manufacturing and Simulation (CAMS) consortium at Purdue University.

\section*{Declaration of generative AI and AI-assisted technologies in the writing process}
During the preparation of this work, the authors used Claude Code (Anthropic) to assist with software development and Claude (Anthropic) to assist with improving the language and readability of the manuscript. After using these tools, the authors reviewed and edited the content as needed and take full responsibility for the content of the publication.



\fontsize{10}{10}\selectfont
\bibliographystyle{model1-num-names}
\bibliography{references.bib}

\appendix

\renewcommand{\thefigure}{A.\arabic{figure}}
\renewcommand{\thetable}{A.\arabic{table}}

\setcounter{figure}{0}
\setcounter{table}{0}

\section{Surrogate Model Training Details and Evaluation Metrics}
\label{app:surrogate_details}

In this appendix, we report the training configuration and test-set error metrics for the three neural network surrogates described in Section~\ref{sec:surrogate_arch}.
All three surrogates share a common training framework.
Each is a multilayer perceptron (MLP) implemented in Flax/JAX and trained with the Adam optimizer and exponential learning-rate decay.
Inputs and outputs are z-score normalized independently, using the mean and standard deviation of the training split.
$L_2$ weight regularization is applied only to the two-dimensional kernel matrices, and not to the bias vectors.
All metrics reported below are computed on a held-out test set from an independent sampling run that was not used during training or validation.

The $L_2$ penalty takes the form $\lambda \sum_l \lVert \mathbf{W}_l \rVert_F^2$, summed over the kernel matrices $\mathbf{W}_l$ of all layers $l$.
The training loss combines the mean-squared error (MSE) and the $L_2$ penalty, $\mathcal{L}_{\text{total}} = w_{\text{mse}} \cdot \text{MSE} + w_{L_2} \cdot L_2$, with the weights held fixed at $\{w_{\text{mse}}, w_{L_2}\} = \{1.0, 10^{-6}\}$ throughout training.

\subsection{Elastic surrogate}
\label{app:elastic_surrogate}

The elastic surrogate predicts the nine effective composite elastic constants $(E_1, E_2, E_3, G_{12}, G_{13}, G_{23}, \nu_{12}, \nu_{13}, \nu_{23})$ from 16 inputs.
These are the transversely isotropic fiber elastic constants $(e_1, e_2, g_{12}, f_{\nu 12}, f_{\nu 23})$, the fiber aspect ratio and mass fraction $(ar, w_f)$, the fiber and matrix densities $(\rho_f, \rho_m)$, the isotropic matrix modulus and Poisson's ratio $(E_m, \nu_m)$, and the five independent orientation tensor components $(a_{11}, a_{22}, a_{12}, a_{13}, a_{23})$.
Table~\ref{tab:app_elastic_config} summarizes the training configuration, Table~\ref{tab:app_elastic_global} reports the global test-set accuracy, and Table~\ref{tab:app_elastic_per_output} reports the per-output accuracy.

\begin{table}[h]
\centering
\caption{Elastic surrogate (\texttt{case\_5}): training configuration.}
\label{tab:app_elastic_config}
\begin{tabular}{ll}
\toprule
Parameter & Value \\
\midrule
Inputs (16)     & $e_1, e_2, g_{12}, f_{\nu 12}, f_{\nu 23}, ar, w_f, \rho_f, E_m, \nu_m, \rho_m, a_{11}, a_{22}, a_{12}, a_{13}, a_{23}$ \\
Outputs (9)     & $E_1, E_2, E_3, G_{12}, G_{13}, G_{23}, \nu_{12}, \nu_{13}, \nu_{23}$ \\
Architecture    & MLP: [128, 512, 256, 256, 128, 64, 16] hidden units \\
Activation      & Swish \\
Weight init.    & Glorot normal (kernels), zeros (biases) \\
Optimizer       & Adam ($\beta_1 = 0.9$, $\beta_2 = 0.999$, $\varepsilon = 10^{-8}$) \\
Learning rate   & $10^{-3}$ initial; exponential decay (rate $= 0.9$, steps $= 10^{6}$) \\
$L_2$ weight    & $\lambda = 10^{-6}$ \\
Loss            & $\mathcal{L}_{\text{total}} = w_{\text{mse}} \cdot \text{MSE} + w_{L_2} \cdot L_2$; fixed weights $\{1.0, 10^{-6}\}$ \\
Epochs / batch  & 501 / 512 \\
Seed            & 112 \\
\bottomrule
\end{tabular}
\end{table}

\begin{table}[h]
\centering
\caption{Elastic surrogate (\texttt{case\_5}): global test-set metrics (elastic and shear moduli in GPa, Poisson's ratios dimensionless).}
\label{tab:app_elastic_global}
\begin{tabular}{ccc}
\toprule
RMSE & MAE & $R^2$ \\
\midrule
0.02327 & 0.01077 & 0.99994 \\
\bottomrule
\end{tabular}
\end{table}

\begin{table}[h]
\centering
\caption{Elastic surrogate (\texttt{case\_5}): per-output test-set metrics.}
\label{tab:app_elastic_per_output}
\begin{tabular}{lccc}
\toprule
Output & RMSE & MAE & $R^2$ \\
\midrule
$E_1$ [GPa]    & 0.03757 & 0.02040 & 0.99983 \\
$E_2$ [GPa]    & 0.04069 & 0.02363 & 0.99980 \\
$E_3$ [GPa]    & 0.03654 & 0.02431 & 0.99986 \\
$G_{12}$ [GPa] & 0.01092 & 0.00723 & 0.99988 \\
$G_{13}$ [GPa] & 0.01379 & 0.00974 & 0.99981 \\
$G_{23}$ [GPa] & 0.01255 & 0.00859 & 0.99984 \\
$\nu_{12}$     & 0.00142 & 0.00098 & 0.99955 \\
$\nu_{13}$     & 0.00156 & 0.00111 & 0.99947 \\
$\nu_{23}$     & 0.00132 & 0.00091 & 0.99964 \\
\bottomrule
\end{tabular}
\end{table}

\FloatBarrier
\subsection{Thermoelastic surrogate}
\label{app:thermoelastic_surrogate}

The thermoelastic surrogate takes the same inputs as the elastic surrogate, together with the transversely isotropic fiber CTEs and the isotropic matrix CTE.
It predicts the full set of elastic constants together with the six components of the composite CTE tensor.
As noted in Section~\ref{sec:surrogate_arch}, the elastic outputs of this surrogate are not used by the agent, which uses the dedicated elastic surrogate of \ref{app:elastic_surrogate} instead.
Table~\ref{tab:app_thermo_config} summarizes the training configuration, Table~\ref{tab:app_thermo_global} reports the global test-set accuracy, and Table~\ref{tab:app_thermo_per_output} reports the per-output accuracy.

\begin{table}[h]
\centering
\caption{Thermoelastic surrogate (\texttt{case\_7}): training configuration.}
\label{tab:app_thermo_config}
\begin{tabular}{ll}
\toprule
Parameter & Value \\
\midrule
Inputs (19)     & $e_1, e_2, g_{12}, f_{\nu 12}, f_{\nu 23}, \alpha_{f1}, \alpha_{f2}, ar, w_f, \rho_f, E_m, \nu_m, \rho_m, \alpha_m, a_{11}, a_{22}, a_{12}, a_{13}, a_{23}$ \\
Outputs (15)    & $E_1$--$E_3$, $G_{12}$--$G_{23}$, $\nu_{12}$--$\nu_{23}$, CTE$_{11}$, CTE$_{22}$, CTE$_{33}$, CTE$_{12}$, CTE$_{13}$, CTE$_{23}$ \\
Architecture    & MLP: [128, 256, 512, 1024, 512, 256, 256, 256, 128, 128] hidden units \\
Activation      & Swish \\
Weight init.    & Glorot normal (kernels), zeros (biases) \\
Optimizer       & Adam ($\beta_1 = 0.9$, $\beta_2 = 0.999$, $\varepsilon = 10^{-8}$) \\
Learning rate   & $10^{-3}$ initial; exponential decay (rate $= 0.9$, steps $= 10^{6}$) \\
$L_2$ weight    & $\lambda = 10^{-6}$ \\
Loss            & $\mathcal{L}_{\text{total}} = w_{\text{mse}} \cdot \text{MSE} + w_{L_2} \cdot L_2$; fixed weights $\{1.0, 10^{-6}\}$ \\
Epochs / batch  & 501 / 512 \\
Seed            & 101 \\
\bottomrule
\end{tabular}
\end{table}

\begin{table}[h]
\centering
\caption{Thermoelastic surrogate (\texttt{case\_7}): global test-set metrics (moduli in GPa, Poisson's ratios dimensionless, CTE in 1/K).}
\label{tab:app_thermo_global}
\begin{tabular}{ccc}
\toprule
RMSE & MAE & $R^2$ \\
\midrule
0.03105 & 0.01376 & 0.99993 \\
\bottomrule
\end{tabular}
\end{table}

\begin{table}[h]
\centering
\caption{Thermoelastic surrogate (\texttt{case\_7}): per-output test-set metrics.}
\label{tab:app_thermo_per_output}
\begin{tabular}{lccc}
\toprule
Output & RMSE & MAE & $R^2$ \\
\midrule
$E_1$ [GPa]      & 0.06990 & 0.05097 & 0.99971 \\
$E_2$ [GPa]      & 0.06221 & 0.04951 & 0.99977 \\
$E_3$ [GPa]      & 0.06392 & 0.04905 & 0.99977 \\
$G_{12}$ [GPa]   & 0.02412 & 0.01860 & 0.99973 \\
$G_{13}$ [GPa]   & 0.02394 & 0.01872 & 0.99973 \\
$G_{23}$ [GPa]   & 0.02145 & 0.01663 & 0.99979 \\
$\nu_{12}$       & 0.00143 & 0.00097 & 0.99950 \\
$\nu_{13}$       & 0.00146 & 0.00100 & 0.99950 \\
$\nu_{23}$       & 0.00150 & 0.00097 & 0.99950 \\
CTE$_{11}$ [1/K] & $2.98\times10^{-7}$ & $2.11\times10^{-7}$ & 0.99988 \\
CTE$_{22}$ [1/K] & $3.25\times10^{-7}$ & $2.34\times10^{-7}$ & 0.99985 \\
CTE$_{33}$ [1/K] & $3.15\times10^{-7}$ & $2.25\times10^{-7}$ & 0.99986 \\
CTE$_{12}$ [1/K] & $1.78\times10^{-7}$ & $1.14\times10^{-7}$ & 0.99969 \\
CTE$_{13}$ [1/K] & $1.63\times10^{-7}$ & $9.98\times10^{-8}$ & 0.99975 \\
CTE$_{23}$ [1/K] & $1.51\times10^{-7}$ & $9.39\times10^{-8}$ & 0.99977 \\
\bottomrule
\end{tabular}
\end{table}

The CTE metrics are reported in 1/K.
The diagonal CTE components are typically of the order of $10^{-5}$--$10^{-4}$~1/K, while the off-diagonal components are near zero for symmetric microstructures.
Therefore, the RMSE and MAE values above should be read relative to these magnitudes.

\FloatBarrier
\subsection{Thermal conductivity surrogate}
\label{app:thermal_surrogate}

The thermal conductivity surrogate predicts the six components of the composite thermal conductivity tensor from the transversely isotropic fiber conductivities, the isotropic matrix conductivity, the fiber aspect ratio and mass fraction, the fiber and matrix densities, and the orientation tensor components.
Unlike the elastic and thermoelastic surrogates, this network uses a ReLU activation.
Table~\ref{tab:app_thermal_config} summarizes the training configuration, Table~\ref{tab:app_thermal_global} reports the global test-set accuracy, and Table~\ref{tab:app_thermal_per_output} reports the per-output accuracy.

\begin{table}[h]
\centering
\caption{Thermal conductivity surrogate (\texttt{case\_6}): training configuration.}
\label{tab:app_thermal_config}
\begin{tabular}{ll}
\toprule
Parameter & Value \\
\midrule
Inputs (12)     & $k_{f1}, k_{f2}, k_m, ar_f, w_f, \rho_f, \rho_m, a_{11}, a_{22}, a_{12}, a_{13}, a_{23}$ \\
Outputs (6)     & $k_{11}, k_{12}, k_{13}, k_{22}, k_{23}, k_{33}$ \\
Architecture    & MLP: [128, 256, 512, 256, 256, 128, 64, 16] hidden units \\
Activation      & ReLU \\
Weight init.    & Glorot normal (kernels), zeros (biases) \\
Optimizer       & Adam ($\beta_1 = 0.9$, $\beta_2 = 0.999$, $\varepsilon = 10^{-8}$) \\
Learning rate   & $10^{-3}$ initial; exponential decay (rate $= 0.9$, steps $= 10^{6}$) \\
$L_2$ weight    & $\lambda = 10^{-6}$ \\
Loss            & $\mathcal{L}_{\text{total}} = w_{\text{mse}} \cdot \text{MSE} + w_{L_2} \cdot L_2$; fixed weights $\{1.0, 10^{-6}\}$ \\
Epochs / batch  & 501 / 512 \\
Seed            & 101 \\
\bottomrule
\end{tabular}
\end{table}

\begin{table}[h]
\centering
\caption{Thermal conductivity surrogate (\texttt{case\_6}): global test-set metrics (conductivity in W/m$\cdot$K).}
\label{tab:app_thermal_global}
\begin{tabular}{ccc}
\toprule
RMSE & MAE & $R^2$ \\
\midrule
0.01598 & 0.00875 & 0.99941 \\
\bottomrule
\end{tabular}
\end{table}

\begin{table}[h]
\centering
\caption{Thermal conductivity surrogate (\texttt{case\_6}): per-output test-set metrics.}
\label{tab:app_thermal_per_output}
\begin{tabular}{lccc}
\toprule
Output & RMSE & MAE & $R^2$ \\
\midrule
$k_{11}$ [W/m$\cdot$K] & 0.02148 & 0.01326 & 0.99927 \\
$k_{12}$ [W/m$\cdot$K] & 0.00681 & 0.00344 & 0.99828 \\
$k_{13}$ [W/m$\cdot$K] & 0.00973 & 0.00604 & 0.99666 \\
$k_{22}$ [W/m$\cdot$K] & 0.02278 & 0.01437 & 0.99922 \\
$k_{23}$ [W/m$\cdot$K] & 0.00689 & 0.00346 & 0.99813 \\
$k_{33}$ [W/m$\cdot$K] & 0.01906 & 0.01192 & 0.99945 \\
\bottomrule
\end{tabular}
\end{table}

\FloatBarrier
\subsection{Notes on data generation and normalization}
\label{app:surrogate_notes}

\begin{itemize}[leftmargin=*]
    \item \textbf{$L_2$ regularization.} Applied only to the two-dimensional kernel weight matrices and not to the bias vectors.
    \item \textbf{Loss weighting.} The weights $\{w_{\text{mse}}, w_{L_2}\} = \{1.0, 10^{-6}\}$ are held fixed throughout training.
    \item \textbf{Normalization.} Z-score normalization is applied independently to inputs and outputs, using the mean and standard deviation of the training split only.
    \item \textbf{Test set.} An independent Sobol sampling draw, disjoint from the training and validation splits, used only for the metrics reported in this appendix.
    \item \textbf{Framework.} All three surrogates are implemented in JAX and Flax (Linen), with Orbax used for checkpointing and Weights \& Biases (WandB) used for training logs.
\end{itemize}

\FloatBarrier
\section{Sensitivity Analysis via the Differentiable Surrogate}
\label{app:sensitivity_demo}

Since the forward surrogates can be evaluated in milliseconds, \texttt{MateriAl} can be used interactively to explore how composite properties respond to changes in microstructure or constituent properties.
In this appendix, we present a conversation in which the user queries a single composite property and then requests parameter sweeps to understand its sensitivity to the fiber mass fraction and fiber orientation.

\begin{center}
\begin{tcolorbox}[
    breakable,
    colback=gray!5,
    colframe=black,
    boxrule=0.6pt,
    arc=2pt,
    left=8pt, right=8pt, top=6pt, bottom=6pt,
    title={\textbf{Sensitivity Exploration} \hfill \textit{Interactive parameter sweeps}},
    fonttitle=\small
]

\begin{tcolorbox}[
    breakable,
    colback=gray!8, colframe=gray!60, boxrule=0.5pt, arc=2pt,
    left=6pt, right=6pt, top=4pt, bottom=4pt,
    title={\textbf{User}}, fonttitle=\small\bfseries, coltitle=black
]
\small
Hi there, for a composite that is 0.2 mass fraction CF T300\_techmer and PESU\_techmer polymer, with aspect ratio of 20. What is the composite's $E_1$ value for $a_{11}=0.7$, $a_{22}=0.2$?
\end{tcolorbox}
\vspace{4pt}
\begin{tcolorbox}[
    breakable,
    colback=gray!3, colframe=gray!40, boxrule=0.5pt, arc=2pt,
    left=6pt, right=6pt, top=4pt, bottom=4pt,
    title={\textbf{\texttt{MateriAl}} \hfill \texttt{\footnotesize\textcolor{gray!70!black}{\ding{110}\ get\_material\_details, predict\_properties}}},
    fonttitle=\small\bfseries, coltitle=black
]
\small
The composite's elastic properties are predicted as follows, using the provided microstructure ($a_{11}=0.7$, $a_{22}=0.2$, fiber mass fraction$=0.2$, aspect ratio$=20$) and constituent properties from the T300\_techmer fiber and PESU\_techmer polymer datasheets:
\vspace{4pt}
\begin{itemize}[leftmargin=1.2em, itemsep=0pt, topsep=2pt]
\item $E_1$ = 11.35~GPa (11346~MPa)
\item $E_2$ = 4.56~GPa (4560~MPa)
\item $E_3$ = 3.80~GPa (3798~MPa)
\item $G_{12}$ = 2.29~GPa (2290~MPa)
\item $G_{13}$ = 1.75~GPa (1754~MPa)
\item $G_{23}$ = 1.47~GPa (1471~MPa)
\item $\nu_{12}$ = 0.395
\item $\nu_{13}$ = 0.353
\item $\nu_{23}$ = 0.406
\end{itemize}
\vspace{4pt}
The axial modulus ($E_1$) is 11.35~GPa, which is the primary result for the print-direction stiffness.
\end{tcolorbox}

\vspace{8pt}
\begin{tcolorbox}[
    breakable,
    colback=gray!8, colframe=gray!60, boxrule=0.5pt, arc=2pt,
    left=6pt, right=6pt, top=4pt, bottom=4pt,
    title={\textbf{User}}, fonttitle=\small\bfseries, coltitle=black
]
\small
I want to know how $E_1$ changes when I change the mass fraction from 0.15 to 0.3. Can you plot it for me please?
\end{tcolorbox}
\vspace{4pt}
\begin{tcolorbox}[
    breakable,
    colback=gray!3, colframe=gray!40, boxrule=0.5pt, arc=2pt,
    left=6pt, right=6pt, top=4pt, bottom=4pt,
    title={\textbf{\texttt{MateriAl}} \hfill \texttt{\footnotesize\textcolor{gray!70!black}{\ding{110}\ plot\_sweep}}},
    fonttitle=\small\bfseries, coltitle=black
]
\small
The plot of $E_1$ (axial modulus) versus fiber mass fraction (0.15 to 0.3) has been generated. The data shows a steady linear increase in $E_1$ as fiber mass fraction rises:
\vspace{4pt}
\begin{itemize}[leftmargin=1.2em, itemsep=0pt, topsep=2pt]
\item At 0.15 mass fraction: $E_1$ = 8.83~GPa
\item At 0.30 mass fraction: $E_1$ = 17.07~GPa
\end{itemize}
\vspace{4pt}
The relationship is approximately linear, with $E_1$ increasing by $\sim$42.5~MPa per 0.01 increase in fiber mass fraction.
\end{tcolorbox}
\vspace{6pt}
\begin{center}
\includegraphics[width=0.6\linewidth]{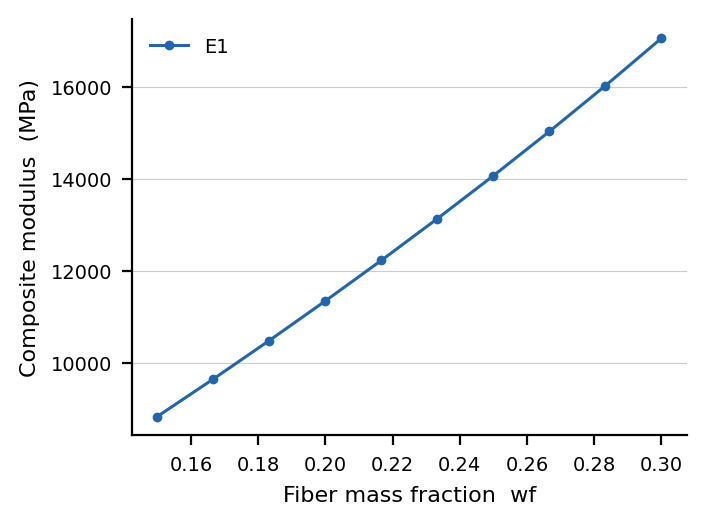}
\end{center}

\vspace{8pt}
\begin{tcolorbox}[
    breakable,
    colback=gray!8, colframe=gray!60, boxrule=0.5pt, arc=2pt,
    left=6pt, right=6pt, top=4pt, bottom=4pt,
    title={\textbf{User}}, fonttitle=\small\bfseries, coltitle=black
]
\small
Can you plot $E_1$ and $E_2$ of the composite fixing mass fraction at 0.2 and change $a_{11}$ from 0.6 to 0.8?
\end{tcolorbox}
\vspace{4pt}
\begin{tcolorbox}[
    breakable,
    colback=gray!3, colframe=gray!40, boxrule=0.5pt, arc=2pt,
    left=6pt, right=6pt, top=4pt, bottom=4pt,
    title={\textbf{\texttt{MateriAl}} \hfill \texttt{\footnotesize\textcolor{gray!70!black}{\ding{110}\ plot\_sweep}}},
    fonttitle=\small\bfseries, coltitle=black
]
\small
The plot of $E_1$ and $E_2$ versus $a_{11}$ (0.6 to 0.8) has been generated. The data shows:
\vspace{4pt}
\begin{itemize}[leftmargin=1.2em, itemsep=0pt, topsep=2pt]
\item $E_1$ increases from 9.44~GPa ($a_{11}=0.6$) to 13.51~GPa ($a_{11}=0.8$)
\item $E_2$ increases from 4.49~GPa ($a_{11}=0.6$) to 4.69~GPa ($a_{11}=0.8$)
\end{itemize}
\vspace{4pt}
$E_1$ is significantly more sensitive to changes in $a_{11}$ than $E_2$, with a $\sim$4.07~GPa increase over the range versus a $\sim$0.20~GPa increase for $E_2$.
\end{tcolorbox}
\vspace{6pt}
\begin{center}
\includegraphics[width=0.6\linewidth]{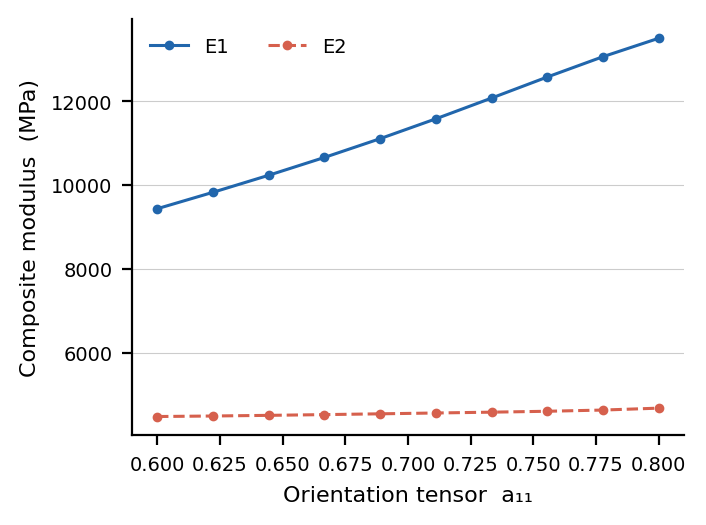}
\end{center}

\vspace{8pt}
\begin{tcolorbox}[
    breakable,
    colback=gray!8, colframe=gray!60, boxrule=0.5pt, arc=2pt,
    left=6pt, right=6pt, top=4pt, bottom=4pt,
    title={\textbf{User}}, fonttitle=\small\bfseries, coltitle=black
]
\small
Let's look at $E_3$ as well --- it should change since $a_{22}$ is fixed.
\end{tcolorbox}
\vspace{4pt}
\begin{tcolorbox}[
    breakable,
    colback=gray!3, colframe=gray!40, boxrule=0.5pt, arc=2pt,
    left=6pt, right=6pt, top=4pt, bottom=4pt,
    title={\textbf{\texttt{MateriAl}} \hfill \texttt{\footnotesize\textcolor{gray!70!black}{\ding{110}\ plot\_sweep}}},
    fonttitle=\small\bfseries, coltitle=black
]
\small
The plot now includes $E_1$, $E_2$, and $E_3$ versus $a_{11}$ (0.6 to 0.8), with $a_{22}$ fixed at 0.2 and fiber mass fraction fixed at 0.2:
\vspace{4pt}
\begin{itemize}[leftmargin=1.2em, itemsep=0pt, topsep=2pt]
\item $E_1$ increases from 9.44~GPa ($a_{11}=0.6$) to 13.51~GPa ($a_{11}=0.8$)
\item $E_2$ increases slightly from 4.49~GPa ($a_{11}=0.6$) to 4.69~GPa ($a_{11}=0.8$)
\item $E_3$ decreases from 4.45~GPa ($a_{11}=0.6$) to 3.54~GPa ($a_{11}=0.8$)
\end{itemize}
\vspace{4pt}
Key observation: as $a_{11}$ (print-direction alignment) increases, $E_3$ drops significantly due to reduced through-thickness fiber orientation ($a_{33} = 1 - a_{11} - a_{22}$ decreases). This aligns with micromechanics expectations: higher in-plane alignment reduces out-of-plane stiffness.
\end{tcolorbox}
\vspace{6pt}
\begin{center}
\includegraphics[width=0.6\linewidth]{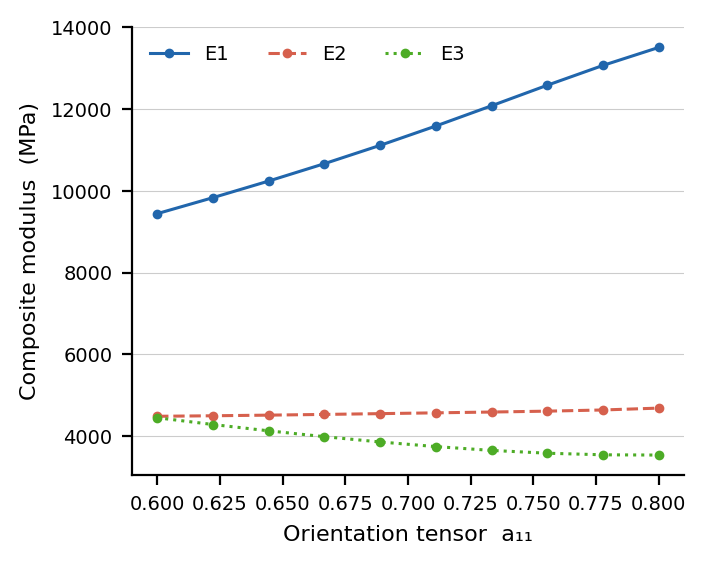}
\end{center}

\end{tcolorbox}

\captionof{figure}{Interactive sensitivity study using the elastic surrogate.
The user first queries a single property, then sweeps the fiber mass fraction and $a_{11}$.
Since the surrogate is fast, each sweep is evaluated on demand.}
\label{fig:sensitivity_demo}
\end{center}


\FloatBarrier
\section{Staged Inverse Characterization Example: T300\_techmer/PESU\_Electrafil\_3DP on CAMRI}
\label{app:staged_characterization}

In this appendix, we present an end-to-end staged inverse characterization session, in which the user supplies elastic, thermoelastic, and thermal conductivity measurements for a T300\_techmer/PESU\_Electrafil\_3DP composite printed on CAMRI.
The card (\texttt{CAMRI\_T300\_PESU\_025\_card}, \texttt{card\_id=15}) is created after the elastic stage and updated after the thermoelastic and thermal stages, and the agent asks for user confirmation before each save.
Table~\ref{tab:app_staged_inputs} lists the process parameters and measurements supplied by the user at each stage.
Tables~\ref{tab:app_staged_elastic}--\ref{tab:app_staged_thermal} report the inferred properties and fit quality for each of the three inverse stages.

\begin{table}[h]
\centering
\caption{User-supplied process parameters and measurements across the three characterization stages.}
\label{tab:app_staged_inputs}
\begin{tabular}{lll}
\toprule
\textbf{Stage} & \textbf{Quantity} & \textbf{Value} \\
\midrule
\multirow{2}{*}{Process}
 & Fiber mass fraction & 0.25 \\
 & Aspect ratio & 20 \\
\midrule
\multirow{3}{*}{Elastic}
 & $E_1$ & 16{,}920~MPa \\
 & $E_2$ & 4{,}850~MPa \\
 & $E_3$ & 3{,}790~MPa \\
\midrule
\multirow{3}{*}{Thermoelastic}
 & CTE$_{11}$ & $4.19\times10^{-6}$~1/K ($\pm 2\times10^{-7}$) \\
 & CTE$_{22}$ & $3.508\times10^{-5}$~1/K ($\pm 2\times10^{-6}$) \\
 & CTE$_{33}$ & $6.5\times10^{-5}$~1/K ($\pm 2\times10^{-6}$) \\
\midrule
Thermal & $K_{11}, K_{22}, K_{33}$ vs.\ $T$ & file-based input (\texttt{PESU\_DATA.csv}) \\
\bottomrule
\end{tabular}
\end{table}

\begin{table}[h]
\centering
\caption{Stage 1: elastic inverse results.}
\label{tab:app_staged_elastic}
\begin{tabular}{ll}
\toprule
\textbf{Quantity} & \textbf{Value} \\
\midrule
$a_{11}$ (print-direction alignment) & 0.7933 \\
$a_{22}$ (transverse alignment) & 0.1708 \\
Matrix modulus $E_m$ (inferred, in-situ) & 2338.2~MPa \\
Matrix Poisson's ratio (fixed, datasheet) & 0.35 \\
Fiber mass fraction / aspect ratio (fixed) & 0.25 / 20.0 \\
Fit error & 0.00000 \\
\bottomrule
\end{tabular}

\vspace{4pt}
\footnotesize The inferred matrix modulus is lower than the neat-resin datasheet value (3200~MPa), which we attribute to in-situ printing effects.
\end{table}

\begin{table}[h]
\centering
\caption{Stage 2: thermoelastic inverse results, showing the inferred constituent CTEs and the fit for each channel.}
\label{tab:app_staged_thermoelastic}
\begin{tabular}{lc}
\toprule
\textbf{Inferred constituent property} & \textbf{Value} \\
\midrule
$f\_cte_1$ (fiber axial CTE) & $-1.03$~ppm/K \\
$f\_cte_2$ (fiber transverse CTE)$^\dagger$ & $7.57$~ppm/K \\
$m\_cte$ (matrix CTE) & $56.52$~ppm/K \\
\bottomrule
\end{tabular}

\vspace{6pt}
\begin{tabular}{lccc}
\toprule
\textbf{Channel} & \textbf{Target (ppm/K)} & \textbf{Predicted (ppm/K)} & \textbf{APE (\%)} \\
\midrule
CTE$_{11}$ & 4.19  & 4.29  & 2.39 \\
CTE$_{22}$ & 35.08 & 34.81 & 0.77 \\
CTE$_{33}$ & 65.00 & 65.14 & 0.21 \\
\bottomrule
\end{tabular}

\vspace{4pt}
\footnotesize $^\dagger$ Flagged as POOR by the identifiability tool.
$f\_cte_2$ is coupled to $m\_cte$ in the model and cannot be uniquely determined from CTE measurements alone, even when all three channels are supplied. The fit error  is zero despite the 2.39\% deviation in CTE11 because the epsilon-insensitive loss assigns no penalty to residuals within the insensitive loss tube.
\end{table}

\begin{table}[h]
\centering
\caption{Stage 3: thermal conductivity inverse results.}
\label{tab:app_staged_thermal}
\begin{tabular}{ll}
\toprule
\textbf{Quantity} & \textbf{Value} \\
\midrule
$k_{f1}$ (fiber longitudinal conductivity) & 13.36~W/m$\cdot$K \\
$k_{f2}$ (fiber transverse conductivity)$^\ddagger$ & 2.84~W/m$\cdot$K \\
Matrix model $k_m(T)$ & $6.15\times10^{-3}\sqrt{T} + 0.1011$~W/m$\cdot$K \\
$k_m$ at 25\textdegree C & 0.132~W/m$\cdot$K \\
Anisotropy ratio $t = k_{f1}/k_{f2}$ & 4.71 \\
Fit error & 0.253\% \\
\bottomrule
\end{tabular}

\vspace{4pt}
\footnotesize $^\ddagger$ We observed that $k_{f2}$ varies between 1.385 and 3.68~W/m$\cdot$K across repeated solves of the same input, while the fit error remains below 0.31\%.
The fit-quality check does not flag this.
This points to practical non-identifiability in the thermal inverse, which we discuss in Section~\ref{sec:conclusions}.
\end{table}

\begin{center}
\begin{tcolorbox}[
    breakable,
    colback=gray!5,
    colframe=black,
    boxrule=0.6pt,
    arc=2pt,
    left=8pt, right=8pt, top=6pt, bottom=6pt,
    title={\textbf{Staged Characterization} \hfill \textit{T300\_techmer / PESU\_Electrafil\_3DP on CAMRI}},
    fonttitle=\small
]

\begin{tcolorbox}[
    breakable,
    colback=gray!8, colframe=gray!60, boxrule=0.5pt, arc=2pt,
    left=6pt, right=6pt, top=4pt, bottom=4pt,
    title={\textbf{User}}, fonttitle=\small\bfseries, coltitle=black
]
\small
I need to characterize a material that was printed on CAMRI, the Fiber: Carbon Fiber T300\_techmer, Polymer: PESU\_Electrafil\_3DP. I know that the mass fraction is 0.25 and aspect ratio is 20.
\end{tcolorbox}
\vspace{4pt}
\begin{tcolorbox}[
    breakable,
    colback=gray!3, colframe=gray!40, boxrule=0.5pt, arc=2pt,
    left=6pt, right=6pt, top=4pt, bottom=4pt,
    title={\textbf{\texttt{MateriAl}} \hfill \texttt{\footnotesize\textcolor{gray!70!black}{\ding{110}\ get\_material\_details (\texttimes 2)}}},
    fonttitle=\small\bfseries, coltitle=black
]
\small
I need the measured elastic properties ($E_1$, $E_2$, $E_3$, $G_{12}$, $G_{13}$, $G_{23}$, $\nu_{12}$, $\nu_{13}$, $\nu_{23}$) in MPa to proceed with characterization. Please provide these values for the CAMRI-printed composite.
\end{tcolorbox}

\vspace{8pt}
\begin{tcolorbox}[
    breakable,
    colback=gray!8, colframe=gray!60, boxrule=0.5pt, arc=2pt,
    left=6pt, right=6pt, top=4pt, bottom=4pt,
    title={\textbf{User}}, fonttitle=\small\bfseries, coltitle=black
]
\small
I know $E_1$ is 16{,}920~MPa, $E_2 = 4{,}850$~MPa, and $E_3 = 3{,}790$~MPa.
\end{tcolorbox}
\vspace{4pt}
\begin{tcolorbox}[
    breakable,
    colback=gray!3, colframe=gray!40, boxrule=0.5pt, arc=2pt,
    left=6pt, right=6pt, top=4pt, bottom=4pt,
    title={\textbf{\texttt{MateriAl}} \hfill \texttt{\footnotesize\textcolor{gray!70!black}{\ding{110}\ check\_identifiability, run\_elastic\_inverse}}},
    fonttitle=\small\bfseries, coltitle=black
]
\small
The elastic inverse completed successfully with a perfect fit (fit\_error $= 0.00000$). Inferred properties:
\vspace{4pt}
\begin{itemize}[leftmargin=1.2em, itemsep=0pt, topsep=2pt]
\item Microstructure: $a_{11} = 0.7933$, $a_{22} = 0.1708$, fiber\_massfrac $= 0.25$, aspect\_ratio $= 20.0$
\item Matrix: modulus $= 2338.2$~MPa (inferred), Poisson ratio $= 0.35$ (fixed from datasheet)
\end{itemize}
\vspace{4pt}
All quality checks passed. The matrix modulus (2338~MPa) is consistent with the polymer's neat modulus (3200~MPa), reflecting in-situ processing effects. Please provide a card name (e.g., ``CAMRI\_T300\_PESU\_025'') to save this characterization.
\end{tcolorbox}

\vspace{8pt}
\begin{tcolorbox}[
    breakable,
    colback=gray!8, colframe=gray!60, boxrule=0.5pt, arc=2pt,
    left=6pt, right=6pt, top=4pt, bottom=4pt,
    title={\textbf{User}}, fonttitle=\small\bfseries, coltitle=black
]
\small
Let's save it as CAMRI\_T300\_PESU\_025\_card.
\end{tcolorbox}
\vspace{4pt}
\begin{tcolorbox}[
    breakable,
    colback=gray!3, colframe=gray!40, boxrule=0.5pt, arc=2pt,
    left=6pt, right=6pt, top=4pt, bottom=4pt,
    title={\textbf{\texttt{MateriAl}} \hfill \texttt{\footnotesize\textcolor{gray!70!black}{\ding{110}\ save\_to\_card}}},
    fonttitle=\small\bfseries, coltitle=black
]
\small
The characterization has been saved as card ID 15 (``CAMRI\_T300\_PESU\_025\_card''). To proceed to Stage 2 (thermoelastic inverse), please provide measured CTE values (CTE$_{11}$, CTE$_{22}$, optionally CTE$_{33}$) in 1/K (convert ppm/K to 1/K by multiplying by $10^{-6}$).
\end{tcolorbox}

\vspace{8pt}
\begin{tcolorbox}[
    breakable,
    colback=gray!8, colframe=gray!60, boxrule=0.5pt, arc=2pt,
    left=6pt, right=6pt, top=4pt, bottom=4pt,
    title={\textbf{User}}, fonttitle=\small\bfseries, coltitle=black
]
\small
Proceed with thermoelastic, I have these measurements: CTE$_{11} = 4.19\times10^{-6}$~1/K (error $2\times10^{-7}$); CTE$_{22} = 3.508\times10^{-5}$~1/K (error $2\times10^{-6}$); CTE$_{33} = 6.5\times10^{-5}$~1/K (error $2\times10^{-6}$).
\end{tcolorbox}
\vspace{4pt}
\begin{tcolorbox}[
    breakable,
    colback=gray!3, colframe=gray!40, boxrule=0.5pt, arc=2pt,
    left=6pt, right=6pt, top=4pt, bottom=4pt,
    title={\textbf{\texttt{MateriAl}} \hfill \texttt{\footnotesize\textcolor{gray!70!black}{\ding{110}\ run\_thermoelastic\_inverse}}},
    fonttitle=\small\bfseries, coltitle=black
]
\small
The thermoelastic inverse completed with a perfect fit (fit\_error $= 0.00000$), but $f\_cte_2$ (fiber transverse CTE) is POORLY identifiable due to inherent coupling with $m\_cte$ (matrix CTE) in the model --- this is a fundamental limitation, not a missing measurement.
\vspace{4pt}

\textbf{Inferred CTEs (in ppm/K):}
\begin{itemize}[leftmargin=1.2em, itemsep=0pt, topsep=2pt]
\item Fiber axial CTE ($f\_cte_1$): $-1.03$~ppm/K (typical for carbon fiber)
\item Fiber transverse CTE ($f\_cte_2$): 7.57~ppm/K (POORly constrained)
\item Matrix CTE ($m\_cte$): 56.52~ppm/K
\end{itemize}
\vspace{4pt}

\textbf{Fit accuracy:}
\begin{itemize}[leftmargin=1.2em, itemsep=0pt, topsep=2pt]
\item CTE$_{11}$: 4.29~ppm/K (target: 4.19~ppm/K, diff: 2.39\%)
\item CTE$_{22}$: 34.81~ppm/K (target: 35.08~ppm/K, diff: 0.77\%)
\item CTE$_{33}$: 65.14~ppm/K (target: 65.00~ppm/K, diff: 0.21\%)
\end{itemize}
\vspace{4pt}
All quality checks passed. The fiber CTE ($f\_cte_1 = -1.03$~ppm/K) aligns with carbon fiber behavior. Save this thermoelastic characterization to card ID 15? (Yes/No)
\end{tcolorbox}

\vspace{8pt}
\begin{tcolorbox}[
    breakable,
    colback=gray!8, colframe=gray!60, boxrule=0.5pt, arc=2pt,
    left=6pt, right=6pt, top=4pt, bottom=4pt,
    title={\textbf{User}}, fonttitle=\small\bfseries, coltitle=black
]
\small
Yes.
\end{tcolorbox}
\vspace{4pt}
\begin{tcolorbox}[
    breakable,
    colback=gray!3, colframe=gray!40, boxrule=0.5pt, arc=2pt,
    left=6pt, right=6pt, top=4pt, bottom=4pt,
    title={\textbf{\texttt{MateriAl}} \hfill \texttt{\footnotesize\textcolor{gray!70!black}{\ding{110}\ save\_to\_card}}},
    fonttitle=\small\bfseries, coltitle=black
]
\small
To proceed with Stage 3 (thermal inverse), please provide the thermal conductivity data in a CSV file with columns: \texttt{temperature\_C}, \texttt{K11\_WmK}, \texttt{K22\_WmK}, \texttt{K33\_WmK} (optional). The file path must be absolute (e.g., \texttt{/final/thermal\_data.csv}). If you have the values directly, share them in the format: \texttt{temperature\_C, K11, K22, K33} (e.g., \texttt{25, 0.52, 0.35, 0.35}).
\end{tcolorbox}

\vspace{8pt}
\begin{tcolorbox}[
    breakable,
    colback=gray!8, colframe=gray!60, boxrule=0.5pt, arc=2pt,
    left=6pt, right=6pt, top=4pt, bottom=4pt,
    title={\textbf{User}}, fonttitle=\small\bfseries, coltitle=black
]
\small
Let's proceed with the thermal inverse; the data is in \texttt{./eval/data/PESU\_DATA.csv}.
\end{tcolorbox}
\vspace{4pt}
\begin{tcolorbox}[
    breakable,
    colback=gray!3, colframe=gray!40, boxrule=0.5pt, arc=2pt,
    left=6pt, right=6pt, top=4pt, bottom=4pt,
    title={\textbf{\texttt{MateriAl}} \hfill \texttt{\footnotesize\textcolor{gray!70!black}{\ding{110}\ run\_thermal\_inverse}}},
    fonttitle=\small\bfseries, coltitle=black
]
\small
The thermal inverse completed successfully with a fit\_error of $2.53\times10^{-3}$ (well below the 0.10 threshold). Inferred properties:
\vspace{4pt}
\begin{itemize}[leftmargin=1.2em, itemsep=0pt, topsep=2pt]
\item Fiber conductivity: $k_{f1} = 13.36$~W/m$\cdot$K (longitudinal), $k_{f2} = 2.84$~W/m$\cdot$K (transverse)
\item Matrix model: $k_m(T) = 6.15\times10^{-3}\sqrt{T} + 0.1011$~W/m$\cdot$K ($k_m$ @ 25\textdegree C $= 0.132$~W/m$\cdot$K)
\item Anisotropy ratio: $t = 4.71$ (consistent with carbon fiber behavior)
\end{itemize}
\vspace{4pt}
All quality checks passed. Save this thermal characterization to card ID 15? (Yes/No)
\end{tcolorbox}

\vspace{8pt}
\begin{tcolorbox}[
    breakable,
    colback=gray!8, colframe=gray!60, boxrule=0.5pt, arc=2pt,
    left=6pt, right=6pt, top=4pt, bottom=4pt,
    title={\textbf{User}}, fonttitle=\small\bfseries, coltitle=black
]
\small
Yes, save it.
\end{tcolorbox}
\vspace{4pt}
\begin{tcolorbox}[
    breakable,
    colback=gray!3, colframe=gray!40, boxrule=0.5pt, arc=2pt,
    left=6pt, right=6pt, top=4pt, bottom=4pt,
    title={\textbf{\texttt{MateriAl}} \hfill \texttt{\footnotesize\textcolor{gray!70!black}{\ding{110}\ save\_to\_card}}},
    fonttitle=\small\bfseries, coltitle=black
]
\small
Characterization complete for card ID 15 (``CAMRI\_T300\_PESU\_025\_card''). All stages (elastic, thermoelastic, thermal) are fully saved. Would you like to predict composite properties (e.g., $E_1$, CTE$_{11}$, $K_{11}$) or generate a plot?
\end{tcolorbox}

\end{tcolorbox}

\captionof{figure}{Staged characterization of T300\_techmer/PESU\_Electrafil\_3DP on CAMRI through the elastic, thermoelastic, and thermal conductivity inverse stages.
The agent asks for user confirmation before each stage is saved to the card.}
\label{fig:staged_chat}
\end{center}

\FloatBarrier
\section{Qwen3 8B Benchmark Results}
\label{app:qwen3_8b_results}

In this appendix, we report the benchmark results obtained with the Qwen3 8B model, which was the agent configuration used earlier in development.
The results for the current Qwen3:30B-A3B (MoE) model are reported in Tables~\ref{tab:mape_elastic}--\ref{tab:category_summary_mape} and Tables~\ref{tab:inv_mape_elastic}--\ref{tab:inverse_summary}.

\begin{table}[htbp]
\centering
\caption{Per-property APE (\%), forward prediction --- elastic properties (Qwen3 8B).}
\label{tab:mape_elastic_8b}
\begin{tabular}{lrrrrrrrrr}
\toprule
\textbf{Prompt} & $E_1$ & $E_2$ & $E_3$ & $G_{12}$ & $G_{13}$ & $G_{23}$ & $\nu_{12}$ & $\nu_{13}$ & $\nu_{23}$ \\
\midrule
E1 & 0.000 & 0.000 & 0.000 & 0.000 & 0.000 & 0.000 & 0.000 & 0.000 & 0.000 \\
E2 & 0.001 & 0.000 & 0.000 & 0.000 & 0.000 & 0.000 & 0.000 & 0.000 & 0.000 \\
E3 & 0.000 & 0.000 & 0.000 & 0.000 & 0.000 & 0.000 & 0.000 & 0.000 & 0.000 \\
E4 & 0.003 & 0.000 & 0.000 & 0.000 & 0.000 & 0.000 & 0.000 & 0.000 & 0.000 \\
E5 & 0.000 & 0.000 & 0.000 & 0.000 & 0.000 & 0.000 & 0.000 & 0.000 & 0.000 \\
E6 & 0.600 & 0.592 & 1.180 & 0.750 & 0.360 & 0.354 & 0.500 & 1.161 & 1.167 \\
\bottomrule
\end{tabular}
\end{table}

\begin{table}[htbp]
\centering
\caption{Per-property APE (\%), forward prediction --- thermoelastic (CTE) properties (Qwen3 8B).}
\label{tab:mape_thermoelastic_8b}
\begin{tabular}{lrrr}
\toprule
\textbf{Prompt} & CTE$_{11}$ & CTE$_{22}$ & CTE$_{33}$ \\
\midrule
T1 & 0.046 & 0.000 & 0.000 \\
T2 & 0.000 & 0.000 & 0.000 \\
T3 & 0.000 & 0.000 & 0.000 \\
\bottomrule
\end{tabular}
\end{table}

\begin{table}[htbp]
\centering
\caption{Per-property APE (\%), forward prediction --- thermal conductivity, by temperature (Qwen3 8B).}
\label{tab:mape_thermal_8b}
\begin{tabular}{lrrrrrrrrr}
\toprule
& \multicolumn{3}{c}{25$^\circ$C} & \multicolumn{3}{c}{50$^\circ$C} & \multicolumn{3}{c}{100$^\circ$C} \\
\cmidrule(lr){2-4} \cmidrule(lr){5-7} \cmidrule(lr){8-10}
\textbf{Prompt} & $k_{11}$ & $k_{22}$ & $k_{33}$ & $k_{11}$ & $k_{22}$ & $k_{33}$ & $k_{11}$ & $k_{22}$ & $k_{33}$ \\
\midrule
K1 & 0.125 & 0.192 & 0.348 & --- & --- & --- & --- & --- & --- \\
K2 & --- & --- & --- & 0.477 & 0.366 & 2.381 & 0.948 & 0.383 & 2.115 \\
K3 & 0.000 & 0.023 & 0.045 & --- & --- & --- & 0.000 & 0.040 & 0.015 \\
\bottomrule
\end{tabular}
\end{table}

\begin{table}[htbp]
\centering
\caption{Category-level summary of the forward prediction benchmark: mean APE by property category and overall (Qwen3 8B).}
\label{tab:category_summary_mape_8b}
\begin{tabular}{lrr}
\toprule
\textbf{Category} & \textbf{Prompts} & \textbf{Mean APE (\%)} \\
\midrule
Forward --- Elastic       & 6  & 0.123 \\
Forward --- Thermoelastic & 3  & 0.005 \\
Forward --- Thermal       & 3  & 0.497 \\
\midrule
\textbf{Overall}          & \textbf{12} & \textbf{0.182} \\
\bottomrule
\end{tabular}

\vspace{4pt}
\footnotesize Tool routing accuracy: 12/12 (100\%).
\end{table}

\begin{table}[htbp]
\centering
\caption{Per-property APE (\%), inverse estimation --- elastic properties (Qwen3 8B).}
\label{tab:inv_mape_elastic_8b}
\begin{tabular}{lrrrr}
\toprule
\textbf{Prompt} & $a_{11}$ & $a_{22}$ & Matrix Modulus & Matrix Poisson \\
\midrule
IE1 & 0.022 & 0.153 & 0.004 & --- \\
IE2 & 0.005 & 0.005 & 0.002 & 0.010 \\
IE3 & ---   & ---   & 0.001 & 0.005 \\
\bottomrule
\end{tabular}
\end{table}

\begin{table}[htbp]
\centering
\caption{Per-property APE (\%), inverse estimation --- thermoelastic (CTE) properties (Qwen3 8B).}
\label{tab:inv_mape_thermoelastic_8b}
\begin{tabular}{lrrr}
\toprule
\textbf{Prompt} & Fiber CTE$_1$ & Fiber CTE$_2$ & Matrix CTE \\
\midrule
IT1 & 12.090 & 36.519 & 1.083 \\
IT2 & 0.165  & 0.000  & 0.004 \\
\bottomrule
\end{tabular}

\vspace{4pt}
\footnotesize IT1 provides only CTE$_{11}$ and CTE$_{22}$ for three free parameters, so the system is under-determined. IT2 adds CTE$_{33}$.
\end{table}

\begin{table}[htbp]
\centering
\caption{Per-property APE (\%), inverse estimation --- thermal conductivity (Qwen3 8B).}
\label{tab:inv_mape_thermal_8b}
\begin{tabular}{lrrrr}
\toprule
\textbf{Prompt} & $k_{f1}$ & $k_{f2}$ & $p_1$ & $p_2$ \\
\midrule
IK1 & 0.000 & 0.006 & 0.043 & 0.414 \\
\bottomrule
\end{tabular}
\end{table}

\begin{table}[htbp]
\centering
\caption{Category-level summary of the inverse estimation benchmark: mean APE by property category and overall (Qwen3 8B).}
\label{tab:inverse_summary_8b}
\begin{tabular}{lrr}
\toprule
\textbf{Category} & \textbf{Prompts} & \textbf{Mean APE (\%)} \\
\midrule
Inverse --- Elastic       & 3 & 0.023 \\
Inverse --- Thermoelastic & 2 & 8.310 \\
Inverse --- Thermal       & 1 & 0.116 \\
\midrule
\textbf{Overall}          & \textbf{6} & \textbf{2.660} \\
\bottomrule
\end{tabular}

\vspace{4pt}
\footnotesize Tool routing accuracy: 8/8 (100\%). IE4 (refusal test) and IK2 (routing only) are excluded from the mean APE.
\end{table}

\end{document}